\documentclass[11pt]{article}

\usepackage[
    letterpaper,
    left=1.12in,
    right=1.12in,
    top=0.90in,
    bottom=1.00in
]{geometry}

\usepackage[T1]{fontenc}
\usepackage{amsmath,amssymb,amsthm}
\usepackage{enumitem}
\usepackage{needspace}
\usepackage{titletoc}
\usepackage[authoryear,round]{natbib}
\usepackage[hidelinks]{hyperref}
\newtheorem{theorem}{Theorem}[section]
\newtheorem{lemma}[theorem]{Lemma}
\newtheorem{proposition}[theorem]{Proposition}
\newtheorem{corollary}[theorem]{Corollary}
\theoremstyle{plain}
\newtheorem{definition}[theorem]{Definition}
\theoremstyle{remark}

\usepackage{algorithm}
\usepackage{algpseudocode}

\DeclareMathOperator{\KL}{KL}

\DeclareMathOperator*{\argmin}{arg\,min}
\newcommand{\E}{\mathbb E}

\newcommand{\G}{\mathcal G}
\newcommand{\F}{\mathcal F}
\newcommand{\one}{\mathbf 1}

\newcommand{\Reg}{\mathrm{Reg}}
\newcommand{\loss}{\mathcal E}
\numberwithin{equation}{section}
\usepackage{graphicx}
\usepackage{xcolor}

\hypersetup{
    colorlinks=false,
    pdfborder={0 0 1},
    linkbordercolor={1 0 0},
    citebordercolor={0 1 0},
    urlbordercolor={0 1 1}
}

\newcommand{\pref}{\pi_{\rm ref}}
\newcommand{\Alg}{\mathsf{Alg}}

\title{\textbf{Regret, Regularization, and Inference: A Three-Dimensional Trade-off in Online Experimental Design}}

\usepackage{authblk}

\author[1]{Zichen Wang}
\author[2]{Zhiheng Zhang$^{*,}$}

\affil[1]{Department of ECE and CSL, University of Illinois Urbana-Champaign}
\affil[2]{School of Statistics and Data Science, 
Shanghai University of Finance and Economics}

\date{}

\begin{document}

\maketitle

\begingroup
\renewcommand{\thefootnote}{\fnsymbol{footnote}}
\footnotetext[1]{Corresponding author: \texttt{zhangzhiheng@mail.shufe.edu.cn}.}
\endgroup

\begingroup
\renewcommand{\thefootnote}
{\fnsymbol{footnote}}
\footnotetext[2]{%
Generative AI tools were used to assist with language
editing, presentation, literature search, experimental
code development, and checks of mathematical accuracy,
proof consistency, notation, and references, including
suggestions for clarifying lemma assumptions and proof
arguments. The authors independently reviewed and
verified all incorporated AI-assisted outputs and take
full responsibility for the final content, including
the theoretical results, proofs, and experiments.%
}
\endgroup

\begin{abstract}

We study online experimental design with KL regularization,
where sequential decisions need to balance KL-regularized
regret minimization with accurate estimation of policy
contrasts.
To study the resulting three-dimensional trade-off among
regret, regularization strength, and inference, we formulate
a minimax frontier that characterizes the smallest achievable
policy-contrast estimation error under a given KL-regularized
regret budget.
Using a computable robust information capacity, we establish
a lower bound on this frontier and develop two algorithms,
\texttt{KL-Calibrated UCB} and \texttt{Offline KL-Calibrated UCB},
that achieve nearly matching upper bounds for sufficiently
large regret budgets.

\end{abstract}

\section{Introduction}\label{sec:introduction}

Online experimental design involves making sequential decisions while collecting data for subsequent statistical inference. Unlike conventional experimental designs with fixed allocation rules, online experiments adapt their treatment allocations based on observed outcomes \citep{kasy2021,hadad2021}. 
This adaptivity creates a fundamental tension between
minimizing cumulative regret (e.g., avoiding the
allocation of patients to less effective treatments)
and accurately estimating treatment effects
(e.g., estimating the average treatment effect
 between different treatments).
Selecting the best treatment minimizes regret but
reduces the observations available for estimating
the effects of other treatments.
This (two-dimensional) regret--inference trade-off has been extensively
studied in online experimental design without
regularization \citep{erraqabi2017,simchilevi2023,liang2023mad,duan2024,zhang2025network}.

In many practical applications, however, sequential decisions
are also subject to regularization.
KL regularization allows a decision-maker to optimize rewards
while controlling deviations from a reference policy.
For instance, an online advertising platform may seek to
improve its policy without deviating substantially from
an existing, well-performing policy, as motivated by
regularized contextual bandit formulations
\citep{fontaine2019}.
The platform may also need to estimate differences in
expected rewards between alternative policies to inform
future decisions.
 While a growing body of work has studied regret minimization
under KL regularization in online bandits and reinforcement
learning \citep{zhao2025,ji2026,wang2026greedy},
less is known about the regret--inference trade-off in
this setting.

KL regularization changes the nature of this trade-off.
In the unregularized setting, an optimal policy may
repeatedly select the best treatment, leaving other
treatments insufficiently sampled for accurate inference.
Under KL regularization, however, the optimal policy
assigns positive probability to every treatment under
a full-support reference policy \citep{zhang2023mathematical,ji2026}.
The regularization strength affects both the sampling
distribution of the optimal policy and the regret cost
of deviating from it.
Consequently, even under the same regret budget,
different regularization strengths may lead to different
levels of inference accuracy, giving rise to a
three-dimensional trade-off among regret, regularization
strength, and inference. This raises two fundamental questions:
\begin{quote}
\itshape
1) What is the smallest inference error achievable under
a given KL-regularized regret budget and regularization
strength? 2) Can we design efficient online algorithms
that achieve a matching upper bound?
\end{quote}

In this paper, we study the three-dimensional
regret--regularization--inference trade-off in online
experimental design under a stochastic multi-armed bandit
model, focusing on the uniform estimation of policy
contrasts, i.e., differences in expected rewards between
arbitrary pairs of policies.
This includes average treatment effect estimation as
a special case.
Our main contributions are summarized as follows.

\begin{enumerate}
    \item We establish a lower bound on the minimax frontier
of the three-dimensional regret--regularization--inference
trade-off by introducing a robust information capacity that characterizes
the worst-case achievable sampling coverage under
a KL-regularized regret budget.
We also develop a method for computing this capacity.
In the weak-regularization limit, our lower bound
exhibits the classical regret--inference trade-off
scaling established by \citet{simchilevi2023}.

\item We develop two algorithms, \texttt{KL-Calibrated UCB}
and \texttt{Offline KL-Calibrated UCB}.
The former efficiently calibrates sampling probabilities
without computing the global robust information capacity,
while the latter uses a precomputed approximation
to avoid per-round bisection.
Both algorithms achieve upper bounds matching our lower
bound up to logarithmic factors for sufficiently large
regret budgets. The sufficient budget threshold nearly matches our
minimax regret lower bound under the conditions
discussed after Corollary~\ref{thm:main}.

\end{enumerate}

The remainder of the paper is organized as follows.
Section~\ref{sec:related} reviews related work.
Section~\ref{sec:setup} introduces the problem formulation
and the robust information capacity.
Section~\ref{sec:lower} establishes the lower bound,
provides a computational procedure for the robust
information capacity, and characterizes its limiting
behavior under strong and weak regularization.
Section~\ref{sec:main} presents the proposed algorithms
and their theoretical guarantees. Section~\ref{sec:experiments} presents numerical experiments.

\section{Related Work}\label{sec:related}

\paragraph{Regret--inference trade-offs.}
The regret--inference trade-off has been extensively
studied in online experimental design.
\citet{erraqabi2017} study the trade-off between
cumulative rewards and arm-estimation accuracy.
More closely related to our work,
\citet{simchilevi2023} characterize the minimax Pareto
frontier between cumulative regret and average
treatment-effect estimation error.
While these works consider the unregularized setting,
we study how KL regularization reshapes the minimax
regret--inference frontier.
In the weak-regularization limit, our lower bound
exhibits the same $R^{-1/2}$ scaling as that established
by \citet{simchilevi2023} (see Proposition~\ref{thm:endpoints}
and the subsequent discussion).
Three-dimensional trade-offs have also been studied by
\citet{shao2026safety}, who consider regret, statistical
inference, and safety in linear bandits, rather than
the interplay between regret, regularization, and inference
studied in this work. \citet{chugg2023entropy} study reward maximization
and population mean estimation in structured bandits,
using entropy and KL regularization as surrogates
for estimator variance rather than as part of the
regret objective.

\paragraph{KL-regularized bandits and reinforcement learning.}
Recent theoretical work has studied
KL-regularized bandits and reinforcement learning
\citep{xiong2024iterative,ye2024preference,
zhao2025,zhao2025sharp,ji2026offline,ji2026}.
Most closely related to our work, \citet{ji2026}
establish regret upper and lower bounds for
KL-regularized multi-armed bandits.
While their work focuses on regret minimization,
we study the trade-off between KL-regularized regret
and inference accuracy.
We also complement their regret lower bound by
establishing a bound that holds uniformly over all
$\eta>0$ (see Proposition~\ref{prop:minimax-regret} and the subsequent discussion). With an appropriate design, our algorithms
nearly match this regret lower bound in both strong
and weak regularization regimes.

The full version of related work is discussed in the
Appendix (Section~\ref{additionalrelatedwork}).

\section{Preliminaries}
\label{sec:setup}

\subsection{Notation}

For any positive integer $m$, let
$[m]=\{1,\ldots,m\}$.
For a finite set $\mathcal A$, let
$\Delta(\mathcal A)$ denote the probability
simplex over $\mathcal A$.
For a vector $x$, write
$\|x\|_\infty=\max_a |x(a)|$.
We use $\one\{E\}$ to denote the indicator
of an event $E$.
For a scalar $x$, write
$x_+=\max\{x,0\}$ and
$[x]_{[0,1]}=\min\{1,\max\{0,x\}\}$.
We use the standard asymptotic notation
$O(\cdot)$ and $\Omega(\cdot)$, with
$\widetilde O(\cdot)$ suppressing
polylogarithmic factors in $K$ and $T$.
The symbols $\lesssim$ and $\gtrsim$ denote inequalities 
up to universal positive constant factors.

\subsection{Problem Setup}

\paragraph{Online interaction.}
We consider an online experiment modeled as a stochastic
multi-armed bandit (MAB) with $T\geq 2$ experimental units
(time horizon) and a finite set of treatments (also
referred to as actions or arms) $\mathcal A$ with
$|\mathcal A|=K\geq 2$.
At each round $t\in[T]$, the learner selects a policy
$\pi_t\in\Delta(\mathcal A)$ (treatment allocation rule) based on past observations,
assigns the $t$-th experimental unit to treatment
$a_t\sim\pi_t$, and observes an outcome (reward) $R_t$.
Each $a\in\mathcal A$ has an independent i.i.d.\
reward stream with unknown mean $r(a)\in[0,1]$
and $1$-sub-Gaussian noise.
Let $\mathcal G_K$ denote the class of bandit instances
satisfying the above assumptions.

\paragraph{Cumulative regret.}
The learner is given a full-support reference policy
$\pref\in\Delta(\mathcal A)$ and a regularization parameter
$\eta>0$. We write
$\pi_{\min}:=\min_{a\in\mathcal A}\pref(a)$.
For a bandit instance $\nu\in\G_K$ with mean reward
function $r$, the KL-regularized objective function is defined as
\begin{equation}
    J_{\nu,\eta}(\pi)
    :=\E_{a\sim\pi}[r(a)]
    -\eta^{-1}\KL(\pi\mid\pref).
    \label{eq:objective}
\end{equation}
A smaller $\eta$ corresponds to stronger regularization,
favoring policies closer to $\pi_{\mathrm{ref}}$, and vice versa. The following lemma characterizes the maximizer of the objective function.

\begin{lemma}[Solution of the KL-Regularized Optimization Problem \citep{zhang2023mathematical,ji2026}]\label{lem:gibbs}
For an arbitrary $\nu\in\G_K$, the unique maximizer
of $J_{\nu,\eta}$ is the Gibbs policy
\begin{equation}
    \pi_{\nu,\eta}^\star(a)
    =\frac{\pref(a)\operatorname{exp}(\eta r(a))}{Z_{\nu,\eta}},
    \label{eq:gibbs}
\end{equation}
where $ Z_{\nu,\eta}
    :=\sum_{a'\in\mathcal A}
    \pref(a')\operatorname{exp}(\eta r(a'))$.
\end{lemma}

For any algorithm $\Alg$ generating a sequence of
policies $\{\pi_t\}_{t=1}^T$ and instance
$\nu\in\G_K$, we define the cumulative
KL-regularized regret as
\begin{equation}
    \Reg_{T,\nu,\eta}(\Alg)
    :=\sum_{t=1}^T
    \left[J_{\nu,\eta}(\pi_{\nu,\eta}^\star)-J_{\nu,\eta}(\pi_t)\right]
    =\eta^{-1}\sum_{t=1}^T
    \KL(\pi_t\mid\pi_{\nu,\eta}^\star).
    \label{eq:regret}
\end{equation}
The second equality follows from the Gibbs
variational identity. We denote the expected
cumulative regret by
$\overline{\Reg}_{T,\nu,\eta}(\Alg)
:=\E_\nu[\Reg_{T,\nu,\eta}(\Alg)]$.

\paragraph{Policy contrasts and the regret--inference trade-off.}

For any two policies $\pi,\pi'\in\Delta(\mathcal A)$,
we define their policy contrast as
\[
    \tau_\nu(\pi,\pi')
    :=\E_{a\sim\pi}[r(a)]
    -\E_{a\sim\pi'}[r(a)].
\]
Note that the KL regularization terms are known given
$\pi$, $\pi'$, $\pi_{\mathrm{ref}}$, and $\eta$,
and hence need not be estimated.
The average treatment effect between two treatments,
as studied by \citet{simchilevi2023}, is recovered
by taking $\pi$ and $\pi'$ to be deterministic policies
selecting the respective treatments.
Given an estimator $\widehat\tau$ of policy contrasts,
we measure its uniform estimation error by
\[
    \loss_\nu(\widehat\tau)
    :=\sup_{\pi,\pi'\in\Delta(\mathcal A)}
    \left|
        \widehat\tau(\pi,\pi')
        -\tau_\nu(\pi,\pi')
    \right|.
\]
This criterion requires accurate estimation of all policy
contrasts simultaneously.

Minimizing regret favors policies close to
$\pi_{\nu,\eta}^\star$, whereas accurate estimation
of all policy contrasts requires sufficient sampling
of every arm. Since $\pi_{\nu,\eta}^\star$ and the
cost of deviating from it depend on $\eta$,
this trade-off also changes with regularization.
We formalize this relationship through the
following minimax frontier.

\begin{definition}[Regret--regularization--inference frontier]\label{def:frontier}
For any regularization parameter $\eta>0$ and
uniform expected regret budget $R\ge 0$,
we define the minimax inference frontier
$\F_\eta(R)$ as
\begin{equation}
\begin{aligned}
    \F_{\eta}(R)
    :=\inf_{\Alg,\ \widehat\tau}\
    & \sup_{\nu\in\G_K}
    \E_\nu[\loss_\nu(\widehat\tau)]\\
    s.t.\quad
    &\sup_{\nu'\in\G_K}
    \overline{\Reg}_{T,\nu',\eta}(\Alg)
    \le R.
\end{aligned}
\label{eq:frontier}
\end{equation}
For simplicity, we suppress the dependence on
$K$, $T$, and $\pref$ in the notation for the
frontier.
The estimator $\widehat\tau$ is constructed from
the actions and rewards collected by $\Alg$.
If no algorithm satisfies the regret constraint,
the frontier is defined as $+\infty$.
\end{definition}

For each fixed $\eta$, the frontier $\F_\eta(R)$
measures the smallest worst-case expected
estimation error achievable under regret budget
$R$. Varying both $R$ and $\eta$ gives rise to
the three-dimensional trade-off among regret,
regularization, and inference.
Moreover, $\F_\eta(R)$ is nonincreasing in $R$,
since a larger budget allows more algorithms
to satisfy the regret constraint.

To understand which regret budgets are feasible, define the minimax KL-regularized regret as
\begin{equation}
\mathfrak R^\star_{T,K}(\eta)
:=
\inf_{\mathrm{Alg}}
\sup_{\nu\in\mathcal G_K}
\overline{\Reg}_{T,\nu,\eta}(\mathrm{Alg}).
\end{equation}
The following lower bound is proved in the Section \ref{sectionA1} in the appendix.

\begin{proposition}[Minimax KL-regularized regret lower bound]
\label{prop:minimax-regret}
Suppose $\pref$ is uniform and $T\ge K\ge2$.
For any $\eta>0$, the minimax KL-regularized
regret satisfies
\begin{equation}
\mathfrak R^\star_{T,K}(\eta)
=
\Omega\left(
\min\left\{
\eta K,\frac{\sqrt{KT}}{\log K}
\right\}
\right).
\label{eq:minimax-regret-lower}
\end{equation}
\end{proposition}

This lower bound helps characterize the feasible regret
budgets for the regret--inference frontier.
In particular, if $R<R^\star_{T,K}(\eta)$, no algorithm
satisfies the regret constraint, and hence
$\mathcal F_\eta(R)=+\infty$.

The pioneering work of \citet{ji2026}
established the first near-optimal regret bounds for KL-regularized
MABs. However, their lower bound requires some care
when $\eta$ is sufficiently small (see Section~\ref{app:compare-ji} in the Appendix for a detailed discussion). In contrast, our bound
holds uniformly over all $\eta>0$.

\subsection{Robust information capacity}\label{section23}

To analyze the frontier $\mathcal F_\eta(R)$, we examine
how the regret budget $R$ constrains the sampling
allocation across arms. 
By Eq.~\eqref{eq:regret} and the convexity of KL divergence,
for any instance \(\nu\), an algorithm with expected cumulative regret at most \(R\) on \(\nu\) must satisfy
\[
\mathrm{KL}(\bar\pi_\nu\|\pi_{\nu,\eta}^\star)
\le \frac{\eta R}{T},
\qquad
\bar\pi_\nu :=
\frac{1}{T}\sum_{t=1}^T\mathbb E_\nu[\pi_t].
\]
Since uniform policy-contrast estimation requires sufficient
coverage of every arm, the least-sampled arm can limit
inference accuracy.
This motivates us to characterize the largest minimum
expected arm count permitted by the regret budget.

\begin{definition}[Robust information capacity]
For any instance $\nu\in\G_K$ and regret budget
$R\ge 0$, define
\begin{align}
N_{\nu,\eta}(R)
&:=\max_{\substack{\pi\in\Delta(\mathcal A)\\
\KL(\pi\mid\pi_{\nu,\eta}^\star)\le \eta R/T}}
\min_{a\in\mathcal A}\pi(a)T,
\label{eq:instance-capacity}\\
N_{\star,\eta}(R)
&:=\inf_{\nu\in\G_K}N_{\nu,\eta}(R).
\label{eq:robust-capacity}
\end{align}
\end{definition}

For simplicity, we suppress the dependence on
$K$, $T$, and $\pref$ in the notation for
the information capacities. 
The quantity $N_{\nu,\eta}(R)$ represents the
maximum common expected arm coverage achievable
within the regret budget when the instance is known.
It therefore serves as an instance-dependent oracle
benchmark. The robust information capacity
$N_{\star,\eta}(R)$ takes the worst case over all
instances and is independent of the true instance
faced by the learner.
As we show in Sections~\ref{sec:lower} and \ref{sec:main}, the robust information
capacity governs both the lower and upper bounds on
the minimax inference frontier.

\section{The regret--regularization--inference frontier}
\label{sec:lower}

In this section, we investigate the
regret--regularization--inference trade-off
through the robust information capacity $N_{\star,\eta}(R)$.
We first establish a minimax lower bound
on the frontier $\mathcal F_\eta(R)$ in terms of
$N_{\star,\eta}(R)$.
We then provide a method for computing
$N_{\star,\eta}(R)$ and analyze its limiting
behavior under strong and weak regularization.

\Needspace{12\baselineskip}
\subsection{Minimax lower bound}

\begin{theorem}[Lower bound on the minimax frontier]
\label{thm:lower}
Under the stochastic MAB setting of Section~\ref{sec:setup},
for every feasible regret budget $R\ge0$,
\begin{equation}
    \F_\eta(R)
    =\Omega\left(
    \frac{1}{\sqrt{1+N_{\star,\eta}(R)}}
    \right).
    \label{eq:lower-bound}
\end{equation}
\end{theorem}

Theorem~\ref{thm:lower} shows that the robust
information capacity determines a fundamental limit
on inference accuracy under a KL-regularized regret
budget. Both the regret budget $R$ and the regularization
parameter $\eta$ affect this limit through
$N_{\star,\eta}(R)$.
We provide a proof sketch below.

\paragraph{Proof sketch of Theorem~\ref{thm:lower}.}
We prove the lower bound in three steps.
First, we use the regret constraint to identify
an arm with a bounded expected sample count.
Second, we perturb the mean reward of this arm
to construct two statistically hard-to-distinguish
bandit instances.
Finally, we apply a two-point testing argument
and take the worst case over instances to establish
the minimax lower bound.

\paragraph{Step 1: Regret-constrained sampling.}
Fix any algorithm $\Alg$ satisfying the uniform regret
budget $R$ and any policy-contrast estimator $\widehat\tau$.
For an arbitrary mean vector $r\in[0,1]^\mathcal{A}$,
consider the Gaussian bandit instance $\nu\in\G_K$
with arm rewards distributed as $\mathcal N(r(a),1)$.
As established in Section~\ref{section23}, the expected average
sampling policy $\bar\pi_\nu$ is feasible for the
capacity program in Eq.~\eqref{eq:instance-capacity}.
Let $N_t(a):=\sum_{s=1}^t\mathbf{1}\{a_s=a\}$
denote the number of times arm $a$ has been selected
by round $t$.
Choosing $a\in\arg\min_{j\in\mathcal A}\bar\pi_\nu(j)$,
we obtain
\begin{equation}
\mathbb E_\nu[N_T(a)]
=T\min_{j\in\mathcal A}\bar\pi_\nu(j)
\le N_{\nu,\eta}(R).
\label{eq:sketch-lower-count}
\end{equation}
Thus, any algorithm satisfying the regret budget must
leave at least one arm with expected sample count
at most $N_{\nu,\eta}(R)$.

\paragraph{Step 2: Constructing a hard alternative.}
We construct another Gaussian instance $\nu'$
by changing only the mean reward of arm $a$
by $\sigma h$, where
$h:=\frac{1}{2\sqrt{1+N_{\nu,\eta}(R)}}$
and $\sigma\in\{-1,1\}$ is chosen so that
the perturbed mean remains in $[0,1]$.
Let $\mathbb P_\nu$ and $\mathbb P_{\nu'}$
denote the distributions of the collected
data under these two instances.
The adaptive likelihood identity gives
\begin{equation}
\begin{aligned}
\KL(\mathbb P_\nu\mid\mathbb P_{\nu'})
=\frac{h^2}{2}\E_\nu[N_T(a)]\le\frac{N_{\nu,\eta}(R)}{8(1+N_{\nu,\eta}(R))}
\le\frac18.
\end{aligned}
\label{eq:sketch-lower-testing-kl}
\end{equation}
Hence, the distributions of the observation histories
under $\nu$ and $\nu'$ are statistically
hard to distinguish.

\paragraph{Step 3: Lower bounding the estimation error.}
Fix any arm $j\ne a$ and consider the policy contrast
between the deterministic policies selecting arms
$a$ and $j$, respectively.
Since $\nu$ and $\nu'$ differ only in the mean
reward of arm $a$, the true contrast differs
by exactly $h$ between the two instances.
By Pinsker's inequality and a two-point testing
argument, any estimator $\widehat\tau$ satisfies
\begin{equation}
\max\left\{
\E_\nu[\loss_\nu(\widehat\tau)],
\E_{\nu'}[\loss_{\nu'}(\widehat\tau)]
\right\}
\ge \frac{3h}{16}
=\frac{3}{32\sqrt{1+N_{\nu,\eta}(R)}}.
\label{eq:sketch-lower-test}
\end{equation}
Since the bound holds for every base mean vector
$r\in[0,1]^\mathcal{A}$, taking the worst case over instances
replaces $N_{\nu,\eta}(R)$ with $N_{\star,\eta}(R)$.
Taking the infimum over all feasible algorithms
and estimators completes the proof. The full proof is provided in the Section~\ref{app:lower} in the appendix.

We next show how to compute the robust
information capacity $N_{\star,\eta}(R)$.

\subsection{Computing the robust information capacity}
\label{sec:capacity-computation}

To compute $N_{\star,\eta}(R)$, we seek the largest
sampling floor $\ell$ such that $\pi(a)\ge\ell$
for every arm, corresponding to at least $T\ell$
expected samples per arm when the allocation $\pi$
is used throughout the horizon.
For a fixed instance $\nu$, minimizing the
per-round KL-regularized regret under this constraint
is equivalent, by Eq. \eqref{eq:regret}, to
minimizing the KL divergence from
$\pi_{\nu,\eta}^\star$.
This motivates the following definition.

\begin{definition}[Common-floor KL projection]
\label{def:floor-projection}
For any full-support policy
$\pi'\in\Delta(\mathcal A)$ and
$\ell\in[0,1/K]$, define
\begin{equation}
P_\ell(\pi')
:=
\argmin_{\substack{
\pi\in\Delta(\mathcal A)\\
\min_{a\in\mathcal A}\pi(a)\ge\ell}}
\KL(\pi\mid\pi').
\label{eq:projection-definition}
\end{equation}
\end{definition}

As shown in Proposition~\ref{prop:robust-floor}
in the appendix, for any full-support policy
$\pi\in\Delta(\mathcal A)$ and $\ell\in[0,1/K]$,
the projection is uniquely given by
\begin{equation}
P_\ell(\pi)(a)=\max\{\ell,\gamma\pi(a)\},
\label{eq:projection-form}
\end{equation}
where $\gamma\in(0,1]$ satisfies
$\sum_{a\in\mathcal A}
\max\{\ell,\gamma\pi(a)\}=1$.
For $\ell<1/K$, this equation uniquely determines
$\gamma$; at $\ell=1/K$, the projection is the
uniform policy. 
The procedure for computing the scaling
factor $\gamma$ is provided in the appendix.

To determine whether a sampling floor $\ell$ is
feasible under the regret budget for every instance,
we define the worst-case KL cost of enforcing
this floor as
\begin{equation}
H_\eta(\ell)
:=
\sup_{\nu\in\G_K}
\KL\left(
P_\ell(\pi_{\nu,\eta}^\star)
\mid\pi_{\nu,\eta}^\star
\right).
\label{eq:capacity-cost}
\end{equation}
By the definition of $H_\eta(\ell)$,
the robust information capacity can be
expressed as
\begin{equation}
N_{\star,\eta}(R)
=
T\max\left\{
\ell\in[0,1/K]:
H_\eta(\ell)\le\frac{\eta R}{T}
\right\}.
\label{eq:capacity-computation}
\end{equation}
A detailed derivation of Eq.~\eqref{eq:capacity-computation} is provided in the Proposition~\ref{prop:robust-floor}
in the appendix.

Although $H_\eta(\ell)$ involves a supremum over
all bandit instances, the following proposition
reduces its computation to binary reward vectors.

\begin{proposition}[Vertex representation]
\label{prop:vertices}
Let $r_\nu$ denote the mean reward vector
of instance $\nu$. For every
$\ell\in[0,1/K]$, we have
\begin{equation}
H_\eta(\ell)
=
\max_{\substack{
\nu\in\G_K\\
r_\nu\in\{0,1\}^K}}
\KL\left(
P_\ell(\pi_{\nu,\eta}^\star)
\mid\pi_{\nu,\eta}^\star
\right).
\label{eq:binary-global-search}
\end{equation}
\end{proposition}

The key observation behind Proposition~\ref{prop:vertices}
is that, with all other reward coordinates fixed,
the projection cost attains its maximum at an endpoint
of each coordinate.
Proposition~\ref{prop:vertices} reduces the computation
of $H_\eta(\ell)$ to at most $2^K$ binary reward
vectors. 
After precomputing the Gibbs policies for these
binary reward vectors, we evaluate their common-floor
KL projection costs at each candidate floor $\ell$
and take the maximum to obtain $H_\eta(\ell)$.
Since $H_\eta(\ell)$ is continuous and nondecreasing
by Proposition~\ref{prop:robust-floor}, we can then use bisection
over $[0,1/K]$ to find the largest $\ell$ satisfying
$H_\eta(\ell)\le\eta R/T$.
The detailed procedure is given in
Algorithm~\ref{alg:exact-capacity} in the appendix,
with its computational complexity analyzed
in Section~\ref{app:capacity-computation} in the appendix. Although this procedure is exponential in $K$,
the online algorithm developed in Section~\ref{sec:main} avoids
computing the robust information capacity explicitly.

\subsection{Two extreme regularization regimes}
\label{sec:endpoints}

To better understand the lower bound in
Theorem~\ref{thm:lower}, we examine
$N_{\star,\eta}(R)$ in two extreme regularization
regimes: $\eta\to0$ and $\eta\to\infty$.
Both limits admit explicit expressions,
as shown in the following proposition.

\begin{proposition}
[Regularization endpoints]
\label{thm:endpoints}
Fix $K,T\ge 2$, a regret budget $R\ge 0$,
and a full-support reference policy $\pref$,
all independently of $\eta$.
Then,
\begin{equation}
\lim_{\eta\rightarrow 0}N_{\star,\eta}(R)
=T\pi_{\min},
\qquad
\lim_{\eta\to\infty}N_{\star,\eta}(R)
=\min\left\{\frac{T}{K},\frac{R}{K-1}\right\}.
\label{eq:endpoint-limits}
\end{equation}
\end{proposition}

As $\eta\to 0$, KL regularization becomes
stronger, keeping the sampling allocation close
to the reference policy $\pref$ under a fixed
regret budget. Consequently, the robust capacity converges to
$T\pi_{\min}$, determined by the least-supported arm
of the reference policy rather than the regret budget.

In contrast, as $\eta\to\infty$, KL-regularized
regret approaches classical MAB regret, and the
robust information capacity converges to
$\min\{T/K,R/(K-1)\}$. For fixed $K$ and
$1\le R\le T$, the capacity-based inference
lower bound in Theorem~\ref{thm:lower}
scales as $R^{-1/2}$ in the limit.
This agrees with the regret--inference trade-off
scaling established by \citet{simchilevi2023}
for classical MAB experimental design.
Although their instance class and inference
criterion differ from ours, both results exhibit
the same inverse-square-root dependence of
estimation error on the regret budget.

\section{\texttt{KL-Calibrated UCB}: Algorithm and Guarantees}
\label{sec:main}

In this section, we develop two algorithms that nearly
match the minimax frontier lower bound established in
Section~\ref{sec:lower} for sufficiently large regret
budgets.
The main idea is to calibrate optimistic Gibbs policies
by enforcing a sampling floor to balance regret
minimization and inference accuracy.
\texttt{KL-Calibrated UCB} adaptively determines the
sampling floor without computing $N_{\star,\eta}(R)$,
while \texttt{Offline KL-Calibrated UCB} uses a fixed
sampling floor based on a precomputed approximation
of this capacity.

\begin{algorithm}[H]
\caption{\texttt{KL-Calibrated UCB}}
\label{alg:dynamic}
\begin{algorithmic}[1]
\State \textbf{Input:} Horizon $T$, number of arms $K$,
       regularization parameter $\eta>0$,
       reference policy $\pref$, and design budget $R\geq 0$.
\State Initialize $N_0(a)=\bar r_0(a)=0$
       for all $a\in\mathcal A$.
\For{$t=1,\ldots,T$}
 \State Compute $\widehat r_{t-1}$
        by \eqref{eq:optimistic-scores}.
 \State Construct $\widehat\pi_t$
        by \eqref{eq:optimistic-gibbs}.
 \State Compute $\ell_t$ by Algorithm~\ref{alg:bisection}
       with input $\widehat\pi_t$.
 \State Set $\pi_t=P_{\ell_t}(\widehat\pi_t)$.
 \State Draw $a_t\sim\pi_t$, observe its reward,
        and update $N_t$ and $\bar r_t$.
\EndFor
\State Form the final reward estimates
$\displaystyle
\widetilde r_T(a)=
\begin{cases}
[\bar r_T(a)]_{[0,1]},&N_T(a)>0,\\
1/2,&N_T(a)=0.
\end{cases}$
\State \textbf{Return:}
$\widehat\tau(\pi,\pi')
=(\pi-\pi')^\top\widetilde r_T$
for $\pi,\pi'\in\Delta(\mathcal A)$.
\end{algorithmic}
\end{algorithm}

\begin{algorithm}[H]
\caption{\texttt{KL Bisection}}
\label{alg:bisection}
\begin{algorithmic}[1]
\State \textbf{Input:} Gibbs policy $q\in\Delta(\mathcal A)$.
\State Set $\ell_{\max}=1/(2K)$ and
       $\ell_{\mathrm{lo}}
       =\min\{\min_a q(a),\ell_{\max}\}$.
\If{$R=0$}
  \State \textbf{Return} $\ell_{\mathrm{lo}}$.
\EndIf
\If{$\KL(P_{\ell_{\max}}(q)\mid q)\le \eta R/(4T)$}
  \State \textbf{Return} $\ell_{\max}$.
\EndIf
\State Set $\ell_{\mathrm{hi}}=\ell_{\max}$.
\While{$\ell_{\mathrm{hi}}>2\ell_{\mathrm{lo}}$}
  \State $\ell_{\mathrm{mid}}
       =(\ell_{\mathrm{lo}}+\ell_{\mathrm{hi}})/2$.
  \If{$\KL(P_{\ell_{\mathrm{mid}}}(q)\mid q)
       \le \eta R/(4T)$}
    \State $\ell_{\mathrm{lo}}=\ell_{\mathrm{mid}}$.
  \Else
    \State $\ell_{\mathrm{hi}}=\ell_{\mathrm{mid}}$.
  \EndIf
\EndWhile
\State \textbf{Return} $\ell_{\mathrm{lo}}$.
\end{algorithmic}
\end{algorithm}

\subsection{Algorithm \texttt{KL-Calibrated UCB}}
\label{sec:algorithm}
 The complete procedure is summarized in Algorithm~\ref{alg:dynamic}.
At each round $t$, \texttt{KL-Calibrated UCB} first constructs an optimistic Gibbs policy
using the approach of \citet{zhao2025} and
\citet{ji2026}. Let $N_t(a)$ denote the number of times arm $a$ has been selected through round $t$, and define its empirical mean reward as
$\bar r_t(a):=
\frac{1}{N_t(a)\vee 1}
\sum_{s=1}^{t}\mathbf{1}\{a_s=a\}R_s$,
with $N_0(a)=\bar r_0(a)=0$. Set
\begin{equation}
\delta=(T+1)^{-3},
\qquad
L=\log\frac{2KT}{\delta}.
\label{eq:algorithm-confidence}
\end{equation}
At round $t$, compute
\begin{equation}
\widehat r_{t-1}(a)
:=
\left[
\bar r_{t-1}(a)+
\sqrt{\frac{8L}{N_{t-1}(a)\vee1}}
\right]_{[0,1]},
\qquad \forall a\in\mathcal A,
\label{eq:optimistic-scores}
\end{equation}
and construct the corresponding Gibbs policy
\begin{equation}
\widehat\pi_t(a)
:=
\frac{\pref(a)\exp(\eta\widehat r_{t-1}(a))}
{\sum_{j\in\mathcal A}
\pref(j)\exp(\eta\widehat r_{t-1}(j))}.
\label{eq:optimistic-gibbs}
\end{equation}
Next, we compute the sampling floor $\ell_t$ via
Algorithm~\ref{alg:bisection} (\texttt{KL Bisection})
with KL budget $\eta R/(4T)$, and set
$\pi_t=P_{\ell_t}(\widehat{\pi}_t)$.
Algorithm~\ref{alg:bisection} uses the parameters
$T$, $\eta$, and $R$ of Algorithm~\ref{alg:dynamic}.
The procedure returns a feasible sampling floor within
a factor of two of the largest feasible floor in
$[0,1/(2K)]$.
Restricting the sampling floor to this interval ensures
that $\pi_t(a)\geq \widehat{\pi}_t(a)/2$ for every arm,
which is useful for controlling regret.
After $T$ rounds, the algorithm constructs the
policy-contrast estimator $\widehat{\tau}(\pi,\pi')$.

The algorithm avoids computing the global
robust information capacity by calibrating
the sampling floor through local KL bisection
at each round. The computational complexity
is analyzed in the Section~\ref{app:calibration-complexity} of the appendix.

\subsection{Regret and inference guarantees}
\label{sec:algorithm-guarantees}

We next establish regret and inference bounds for \texttt{KL-Calibrated UCB}. To state the result, define 
\begin{equation}
 B_{T,K}(\eta)
 :=\min\!\left\{
     96\eta LK(2+\log T),\;
     8\sqrt{2L}\bigl(K+\sqrt{KT}\bigr)
   \right\}+2T\delta,
 \label{eq:overhead}
\end{equation}
where $L$ and $\delta$ are defined in
\eqref{eq:algorithm-confidence}.

\begin{theorem}[\texttt{KL-Calibrated UCB}]
\label{thm:upper}
For every $K,T\ge2$, $\eta>0$, full-support
reference policy $\pref$, and design budget $R\ge0$,
Algorithm~\ref{alg:dynamic} satisfies
\begin{align}
 \sup_{\nu\in\G_K}
 \overline{\Reg}_{T,\nu,\eta}(\Alg)
 &\le B_{T,K}(\eta)+\frac R2,
 \label{eq:robust-regret}\\
 \sup_{\nu\in\G_K}\E_\nu
       \left[\loss_\nu(\widehat\tau)\right]
 &= O\left(\min\left\{1,
       \sqrt{\frac{\log(K)}
       {1+N_{\star,\eta}(R)}}\right\}\right).
 \label{eq:robust-risk}
\end{align}
\end{theorem}

Theorem~\ref{thm:upper} separates the learning overhead
$B_{T,K}(\eta)$ from the additional regret incurred
by enforcing a sampling floor.
When $R=\Theta(B_{T,K}(\eta))$, the resulting regret
bound nearly matches the minimax regret lower bound
in Proposition~\ref{prop:minimax-regret}.
Meanwhile, the inference error is controlled by the robust
information capacity $N_{\star,\eta}(R)$, although the
algorithm does not compute this quantity.
We outline the proof as follows.

\paragraph{Proof sketch of Theorem~\ref{thm:upper}.}

 We prove the upper bound in three steps. First, we establish a lower bound on the sampling probability of each arm and an upper bound on the cumulative KL divergence. Second, we establish the regret bound by controlling the reward estimation errors. Finally, we use the minimum sampling probability to bound the inference error.

\paragraph{Step 1: Local calibration and robust coverage.} 
Since $\widehat r_{t-1}$ are clipped
to $[0,1]$, the policy $\widehat\pi_t$ belongs
to the Gibbs-policy family considered in
Section~\ref{sec:capacity-computation}.
By Eq. \eqref{eq:capacity-cost} and Eq. \eqref{eq:capacity-computation}, we have
\begin{equation}
\begin{aligned}
\KL\!\left(
P_{\ell^\star}(\widehat\pi_t)
\middle\|\widehat\pi_t
\right)
&\le H_\eta\!\left(\frac{N_{\star,\eta}(R)}{T}\right)\le \frac{\eta R}{T}.
\end{aligned}
\label{eq:sketch-upper-capacity}
\end{equation}
where $\ell^\star=N_{\star,\eta}(R)/T$. Consider the mixture $\widetilde\pi_t
=\frac14 P_{\ell^\star}(\widehat\pi_t)
+\frac34\widehat\pi_t$.
Since $P_{\ell^\star}(\widehat\pi_t)$ assigns at least $\ell^\star$ probability to every arm, $\widetilde\pi_t$ has a minimum sampling probability of at least $\ell^\star/4$. By the optimality of the common-floor projection and convexity of KL divergence,
\begin{equation}
\begin{aligned}
\KL\!\left(
P_{\ell^\star/4}(\widehat\pi_t)
\mid\widehat\pi_t
\right)
&\le \KL(\widetilde\pi_t\mid\widehat\pi_t)\\
&\le \frac14
\KL\!\left(
P_{\ell^\star}(\widehat\pi_t)
\mid \widehat\pi_t
\right)\\
&\le \frac{\eta R}{4T}.
\end{aligned}
\label{eq:sketch-upper-comparison}
\end{equation}
Thus, the largest feasible sampling floor is at least \(\ell^\star/4\).

Algorithm~\ref{alg:bisection} returns a feasible sampling floor at least half as large as the maximum feasible value. Since $\pi_t=P_{\ell_t}(\widehat\pi_t)$, we obtain
\begin{equation}
 \pi_t(a)\ge\frac{N_{\star,\eta}(R)}{8T}
 \quad(\forall a,t),
 \qquad
 \frac1\eta\sum_{t=1}^T
 \KL(\pi_t\mid\widehat\pi_t)
 \le\frac R4.
 \label{eq:sketch-upper-certificates}
\end{equation}

\paragraph{Step 2: Controlling cumulative regret.}
Since $\ell_t\le 1/(2K)$, we have $\widehat\pi_t(a)\le 2\pi_t(a)$ for all $a\in\mathcal A$. Applying Lemma~\ref{lem:learning-inference} in the appendix, which bounds the regret in terms of the reward estimation errors and the cumulative KL divergence, we obtain
\begin{equation}
 \begin{aligned}
 \sup_{\nu\in\G_K}
 \overline{\Reg}_{T,\nu,\eta}(\Alg)
 &\le B_{T,K}(\eta)
 +\frac2\eta
 \sup_{\nu\in\G_K}\E_\nu
 \sum_{t=1}^T
 \KL(\pi_t\mid\widehat\pi_t)\\
 &\le B_{T,K}(\eta)+\frac R2.
 \end{aligned}
 \label{eq:sketch-upper-regret}
\end{equation}

\paragraph{Step 3: Controlling inference error.}
By the sampling guarantee in \eqref{eq:sketch-upper-certificates} and standard concentration bounds for adaptive sampling, we obtain
\begin{equation}
 \begin{aligned}
 \sup_{\nu\in\G_K}\E_\nu
 [\loss_\nu(\widehat\tau)]
 &\le 2\sup_{\nu\in\G_K}
 \E_\nu\|\widetilde r_T-r\|_\infty\\
 &\le C\min\left\{1,
 \sqrt{\frac{\log(2K)}
 {1+N_{\star,\eta}(R)}}\right\},
 \end{aligned}
 \label{eq:sketch-upper-inference}
\end{equation}
for a universal constant $C>0$.
This completes the proof sketch. Full proofs are provided in the Section~\ref{app:exact} of the appendix.

\par\medskip\noindent

We now combine Theorems~\ref{thm:lower}
and~\ref{thm:upper} to characterize the
minimax regret--inference frontier.
When $R\ge 2B_{T,K}(\eta)$,
Theorem~\ref{thm:upper} guarantees
$B_{T,K}(\eta)+R/2\le R$,
so Algorithm~\ref{alg:dynamic} is feasible
under regret budget $R$.
Together with Theorem~\ref{thm:lower},
this yields the following result.

\begin{corollary}[Near-minimax regret--inference frontier]
\label{thm:main}
For every $K,T\ge2$, $\eta>0$, full-support reference policy $\pref$, and $R\ge2B_{T,K}(\eta)$,
\begin{equation}
 \frac{1}{\sqrt{1+N_{\star,\eta}(R)}}
 \lesssim \F_\eta(R)
 \lesssim \min\!\left\{1,
 \sqrt{\frac{\log(K)}{1+N_{\star,\eta}(R)}}
 \right\}.
 \label{eq:main-frontier}
\end{equation}
\end{corollary}

Corollary~\ref{thm:main} shows that \texttt{KL-Calibrated UCB}
achieves the minimax inference error up to a factor
of $\sqrt{\log K}$ whenever $R\ge 2B_{T,K}(\eta)$.
For a uniform reference and $T\ge K$,
Proposition~\ref{prop:minimax-regret} shows that the
minimax regret-only learning cost is at least
$\widetilde\Omega(\min\{\eta K,\sqrt{KT}\})$,
while
$B_{T,K}(\eta)
=\widetilde O(\min\{\eta K,\sqrt{KT}\})+O(T^{-2})$.
Thus, the sufficient budget threshold matches
the minimax regret-only lower bound up to
logarithmic factors and a vanishing additive term.

\subsection{Algorithm \texttt{Offline KL-Calibrated UCB}}

We also propose \texttt{Offline KL-Calibrated UCB},
an offline variant that precomputes a feasible
approximation $\tilde{z}_R$ of $N_{\star,\eta}(R)/T$ satisfying
$\frac{N_{\star,\eta}(R)}{2T}
\leq \tilde{z}_R \leq
\frac{N_{\star,\eta}(R)}{T}$.
Unlike \texttt{KL-Calibrated UCB}, which calibrates the
sampling floor at every round, the offline variant
uses a fixed sampling floor $\ell_{\mathrm{off}}=\tilde{z}_R/4$
throughout the experiment.
The complete procedure is given in
Algorithm~\ref{alg:offline-capacity} in the appendix.

As established in Theorem~\ref{thm:offline-capacity},
\texttt{Offline KL-Calibrated UCB} achieves the same
regret and inference bounds as \texttt{KL-Calibrated UCB}.
The main difference is computational:
\texttt{KL-Calibrated UCB} performs efficient local KL
bisection at every round and scales to large $K$,
whereas the offline variant avoids per-round bisection
at the cost of precomputing the robust capacity
approximation over up to $2^K$ binary reward vectors.
Thus, the offline variant is more suitable for small $K$.
A detailed complexity analysis is provided in
Section~\ref{app:offline-complexity} in the appendix.

\section{Experiments}
\label{sec:experiments}

\paragraph{Setup.}

We consider a stochastic multi-armed bandit with
$K=5$ and $T=10{,}000$.
The mean reward vector is
$r=(0.8,0.6,0.5,0.4,0.2)$, and rewards are
generated with independent Gaussian noise
of unit variance.
We use a reference policy
$\pi_{\mathrm{ref}}=(0.4,0.25,0.15,0.12,0.08)$
and consider three regularization parameters
$\eta\in\{0.1,10,100\}$.

We compare our \texttt{KL-Calibrated UCB} and \texttt{Offline
KL-Calibrated UCB} with the \texttt{KL-UCB} algorithm
of \citet{ji2026} and uniform sampling. For our algorithms, we set the design budget to
$R=2\min\{\eta K \log(T)^2,\sqrt{KT\log(T)}\}$.
All experiments are conducted over 50 independent runs. We report the mean cumulative regret and the distribution of final uniform policy-contrast estimation errors.

\begin{figure*}[t]
    \centering
    \includegraphics[width=0.8\textwidth]{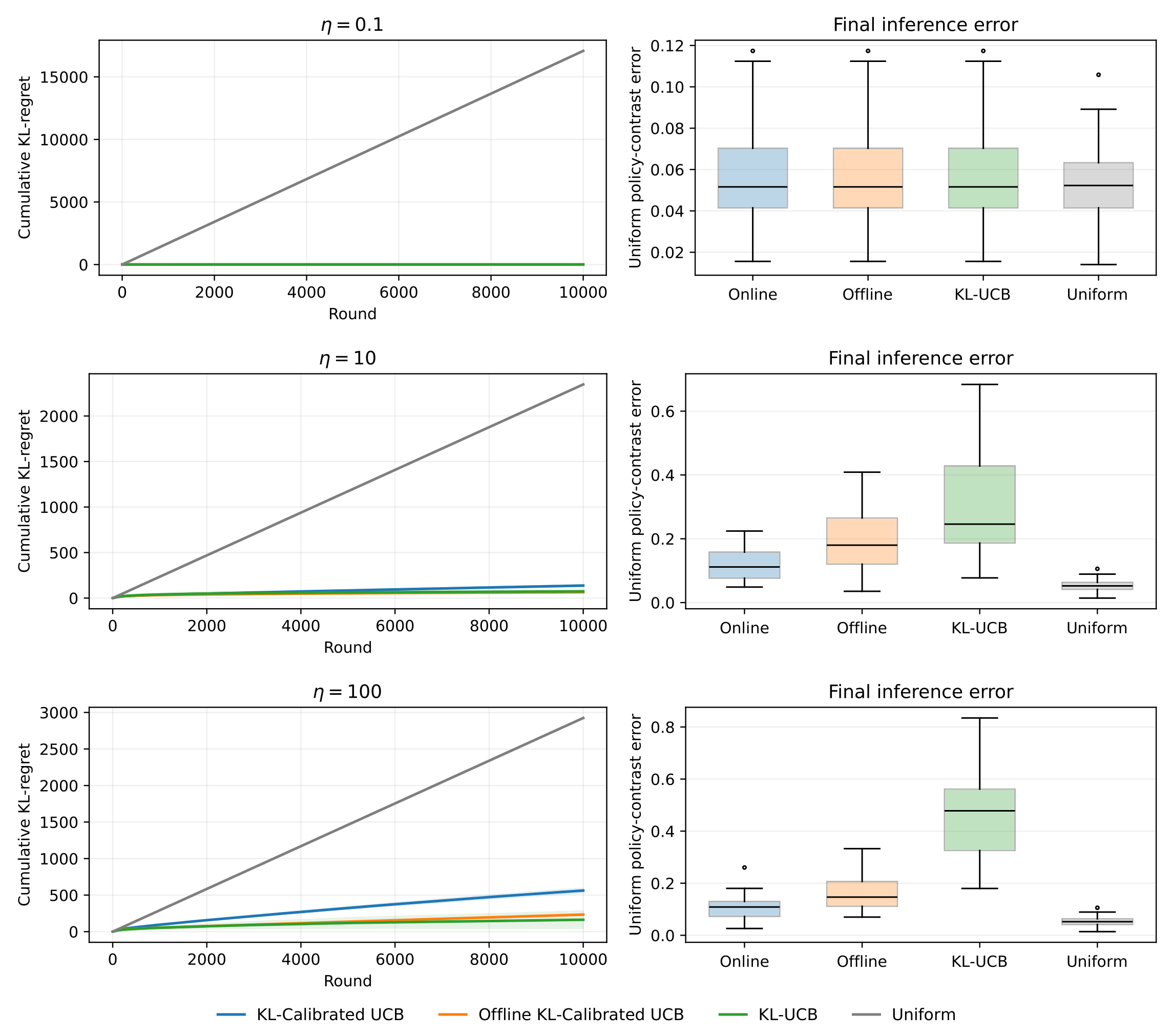}
    \caption{
        Regret--inference trade-offs under different
        KL regularization strengths
        $\eta\in\{0.1,10,100\}$.
    }
    \label{fig:main_experiments}
\end{figure*}

\paragraph{Results.}
The results are shown in Figure~\ref{fig:main_experiments}.
Under strong regularization ($\eta=0.1$),
all algorithms perform similarly in inference,
while uniform sampling incurs much larger regret.
As regularization weakens ($\eta=10,100$),
\texttt{KL-UCB} achieves the lowest regret but suffers
from large inference errors. Our methods substantially reduce inference error compared with \texttt{KL-UCB} while incurring much less cumulative regret than uniform sampling.

These observations illustrate how KL regularization affects the regret–inference trade-off.
For small $\eta$, the optimal Gibbs policy remains
close to the reference policy, ensuring sufficient
sampling across arms even without additional
exploration. As $\eta$ increases, \texttt{KL-UCB}
concentrates on high-reward arms, leading to
insufficient sampling of suboptimal arms and
larger inference errors. Our algorithms mitigate
this issue through sampling-floor calibration,
improving inference accuracy at the cost of
additional regret.

Additional experiments examining the effect of
varying the design budget $R$ are presented
in Appendix~\ref{app:budget}.

\bibliographystyle{plainnat}
\bibliography{references}

\clearpage
\appendix

\section*{Contents}

\startcontents[appendices]

\vspace{1.5em}

\printcontents[appendices]{}{1}{
\setcounter{tocdepth}{3}
}

\clearpage

\section{List of Notation}
\label{app:notation}

We summarize the main notation used throughout
the paper. 

\paragraph{Problem setup.}
\begin{center}
\renewcommand{\arraystretch}{1.15}
\begin{tabular}{@{}p{0.29\linewidth}p{0.65\linewidth}@{}}
\hline
\textbf{Notation} & \textbf{Description}\\
\hline
$\mathcal A$, $K$
    & Action set and number of arms, $K=|\mathcal A|$.\\
$T$, $t$
    & Time horizon and round index.\\
$\Delta(\mathcal A)$
    & Probability simplex over $\mathcal A$.\\
$\nu$, $\mathcal G_K$
    & Bandit instance and the class of admissible instances.\\
$r(a)$, $r$
    & Mean reward of arm $a$ and the mean reward vector.\\
$\pi_{\mathrm{ref}}$, $\pi_{\min}$
    & Reference policy and its minimum probability.\\
$\eta$
    & Regularization parameter.\\
$J_{\nu,\eta}(\pi)$
    & KL-regularized objective function.\\
$\pi_{\nu,\eta}^\star$
    & Optimal Gibbs policy for instance $\nu$ under regularization strength $\eta$.\\
$Z_{\nu,\eta}$
    & Gibbs normalization constant.\\
$\pi_t$, $a_t$
    & Sampling policy and selected arm at round $t$.\\
$\Reg_{T,\nu,\eta}(\Alg)$
    & Cumulative KL-regularized regret.\\
$\overline{\Reg}_{T,\nu,\eta}(\Alg)$
    & Expected cumulative KL-regularized regret.\\
$\mathfrak R^\star_{T,K}(\eta)$
    & Minimax KL-regularized regret.\\
$\tau_\nu(\pi,\pi')$
    & True policy contrast between $\pi$ and $\pi'$.\\
$\widehat\tau(\pi,\pi')$
    & Estimated policy contrast.\\
$\mathcal E_\nu(\widehat\tau)$
    & Uniform policy-contrast estimation error.\\

$\mathcal F_\eta(R)$
    & Three-dimensional regret--regularization--inference frontier.\\
\hline
\end{tabular}
\end{center}

\paragraph{Information capacity.}
\begin{center}
\renewcommand{\arraystretch}{1.15}
\begin{tabular}{@{}p{0.29\linewidth}p{0.65\linewidth}@{}}
\hline
\textbf{Notation} & \textbf{Description}\\
\hline
$N_{\nu,\eta}(R)$
    & Instance-dependent information capacity.\\
$N_{\star,\eta}(R)$
    & Robust information capacity.\\
$P_\ell(q)$
    & KL projection of $q$ onto the simplex with
      minimum probability $\ell$.\\
$H_\eta(\ell)$
    & Worst-case KL cost of enforcing floor $\ell$.\\
\hline
\end{tabular}
\end{center}

\paragraph{Algorithms and guarantees.}
\begin{center}
\renewcommand{\arraystretch}{1.15}
\begin{tabular}{@{}p{0.29\linewidth}p{0.65\linewidth}@{}}
\hline
\textbf{Notation} & \textbf{Description}\\
\hline
$N_t(a)$
    & Number of times arm $a$ is sampled through round $t$.\\
$\bar r_t(a)$
    & Empirical mean reward of arm $a$.\\
$\widehat r_{t-1}(a)$
    & Clipped optimistic reward estimate at round $t$.\\
$\widehat\pi_t$
    & Optimistic Gibbs policy at round $t$.\\
$\ell_t$
    & Sampling floor selected by local KL bisection.\\
$\widetilde r_T$
    & Final clipped empirical reward estimate vector.\\

\hline
\end{tabular}
\end{center}

\section{Related work}\label{additionalrelatedwork}

\paragraph{Online experimental design and regret--inference trade-offs.}
Online experimental design faces a fundamental
trade-off between maximizing cumulative rewards
and collecting sufficient data for accurate
statistical inference.
\citet{erraqabi2017} study the trade-off between
cumulative rewards and arm-estimation accuracy.
\citet{simchilevi2023} characterize the minimax
Pareto trade-off between cumulative regret and
treatment-effect estimation error and develop
a corresponding experimental design.
\citet{simchilevi2023nonstationary} further
investigate regret--inference trade-offs under
nonstationary linear trends.
More recently, \citet{sahu2026current} establish
near-matching minimax bounds for the trade-off
between dynamic regret and current treatment-effect
inference in nonstationary bandits.
\citet{liang2023mad} propose a mixture adaptive
design that balances regret minimization with
anytime-valid treatment-effect inference.
\citet{lin2026} investigate the benefits of
adaptive sampling for estimation precision
and develop policies under a joint
inference--regret objective. \citet{ma2026optimal} provide a geometric
characterization of the trade-off between regret and
confidence interval length in stochastic bandits.

Recent work examines
regret--inference trade-offs in more structured
settings.
\citet{duan2024} study high-dimensional
contextual bandits, establishing conditions
under which low regret and efficient inference
can be achieved simultaneously.
Under network interference,
\citet{wang2025network} and \citet{zhang2025network}
investigate regret--inference trade-offs
when treatment assignments affect the
outcomes of interconnected units.
\citet{xie2026} characterize Pareto-optimal
experimental designs in combinatorial bandits.
Related to our three-dimensional formulation,
\citet{shao2026safety} characterize a Pareto
trade-off among regret, inference, and safety
in linear bandits. 

In contrast to these works, we investigate
a three-dimensional trade-off among regret,
KL regularization strength, and inference,
characterizing how regularization reshapes
the minimax regret--inference frontier.

\paragraph{KL-regularized bandits and reinforcement learning.}
Regularization has been extensively studied
in reinforcement learning, particularly for
regularized policy optimization and its
convergence guarantees
\citep{geist2019,cen2022,zhan2023}.
Recent theoretical work has further established
regret and sample-complexity guarantees for
KL-regularized multi-armed bandits
\citep{ji2026,ji2026offline},
contextual bandits and reinforcement learning
\citep{zhao2025,zhao2025sharp,
hong2026misspec,wang2026greedy}.
Related developments in RLHF and preference-based
learning investigate sample (regret)-efficient policy
optimization under preference feedback
\citep{xiong2024iterative,ye2024preference,
xie2025exploratory,wu2025greedy}.
KL-regularized learning has also been extended
to zero-sum Markov games
\citep{nayak2026games}.

Among these works, \citet{ji2026} consider
a KL-regularized multi-armed bandit setting closely related
to ours. 
These studies primarily focus on learning
near-optimal policies or minimizing regret,
rather than regret--inference trade-offs.

\section{Proofs for Section~\ref{sec:setup}}\label{section2}

\subsection{Proof of Proposition~\ref{prop:minimax-regret}}\label{sectionA1}

We prove Proposition~\ref{prop:minimax-regret} using two complementary
lower bounds based on the Gaussian subfamily of
$\G_K$, where each arm $a\in\mathcal A$ has an
independent $\mathcal N(r(a),1)$ reward stream
with $r(a)\in[0,1]$.
The first bound exploits uncertainty in the
unknown reward means and is particularly useful
for small $\eta$.

\begin{lemma}[Bayesian regret lower bound]
\label{lem:app-minimax-bayes}
For a uniform reference policy, every $K,T\ge2$ and $\eta>0$ satisfy
\begin{equation}
 \mathfrak R^\star_{T,K}(\eta)
 \ge \frac{\eta K}{16e\pi^2} \log\!\left(
 1+\frac{T}{K\max\{1,\eta^2\}}\right).
 \label{eq:app-minimax-bayes-simple}
\end{equation}
\end{lemma}

For larger $\eta$, we consider bandit instances
that are difficult to distinguish and obtain
the following complementary lower bound.

\begin{lemma}[Testing regret lower bound]
\label{lem:app-minimax-testing}
For a uniform reference policy, every $K,T\ge2$, $\eta>0$,
and integer $1\le t\le T$ satisfy
\begin{equation}
 \mathfrak R^\star_{T,K}(\eta)
 \ge\left[\frac{\min\{t,\sqrt{Kt}\}}{8}-\frac{t\log K}{\eta}\right]_+.
 \label{eq:app-minimax-testing-simple}
\end{equation}
\end{lemma}

\begin{proof}[Proof of Proposition~\ref{prop:minimax-regret}]
We combine Lemmas~\ref{lem:app-minimax-bayes}
and~\ref{lem:app-minimax-testing}
by considering two regimes of $\eta$.

\emph{Case 1: $0<\eta\le\sqrt{T/K}$.}
Since $\max\{1,\eta^2\}\le T/K$,
Lemma~\ref{lem:app-minimax-bayes} yields $\mathfrak R^\star_{T,K}(\eta)
\gtrsim \eta K$.

\emph{Case 2: $\eta>\sqrt{T/K}$.}
We distinguish two possibilities.

If $\eta<16\log K$, using
$\log(1+x)\ge x/(1+x)$ in
Lemma~\ref{lem:app-minimax-bayes} gives
\[
\begin{aligned}
\mathfrak R^\star_{T,K}(\eta)
&\gtrsim \frac{\eta KT}{T+K\eta^2}\\
&\gtrsim \frac{T}{\eta}\\
&\gtrsim \frac{\sqrt{KT}}{\log K}.
\end{aligned}
\]

Otherwise, $\eta\ge16\log K$.
Choose $t=\left\lfloor
\min\left\{
T,\,
K\left(\frac{\eta}{16\log K}\right)^2
\right\}
\right\rfloor$.
Since $T\ge K\ge2$, we have $K\le t\le T$.
Moreover, based on the definition of $t$, we have
\[
\frac{t\log K}{\eta}
\le\frac{\sqrt{Kt}}{16}.
\]
Lemma~\ref{lem:app-minimax-testing}
therefore yields
\[
\mathfrak R^\star_{T,K}(\eta)
\ge\frac{\sqrt{Kt}}{16}.
\]
The expression inside the floor is at least
$K\ge2$, so $t$ is at least half of
that expression. Consequently,
\[
\begin{aligned}
\mathfrak R^\star_{T,K}(\eta)
&\gtrsim
\min\left\{
\sqrt{KT},\,
\frac{K\eta}{\log K}
\right\}\\
&\gtrsim
\frac{\sqrt{KT}}{\log K},
\end{aligned}
\]
where the last inequality uses
$\eta>\sqrt{T/K}$.

Combining the two cases, we conclude that
\[
\mathfrak R^\star_{T,K}(\eta)
=\Omega\left(
\min\left\{
\eta K,\frac{\sqrt{KT}}{\log K}
\right\}
\right).
\]
\end{proof}

\begin{proof}[Proof of Lemma~\ref{lem:app-minimax-bayes}]
Fix the uniform reference policy $\pref$ and an
arbitrary adaptive algorithm.
We first construct a prior on the unknown reward
means and lower bound their posterior variance.
We then show that uncertainty in the reward
means leads to unavoidable KL-regularized
regret at each round.
Summing these bounds over time gives the result.

For any $x\in[0,1]^K$, let $\nu_x$ denote
the Gaussian bandit instance with mean rewards
$x(a)$, $a\in\mathcal A$.
Define its optimal regularized value as
\[
\Psi_\eta(x)
:=J_{\nu_x,\eta}(\pi_{\nu_x,\eta}^\star)
=\frac1\eta\log\left(
\sum_{a\in\mathcal A}
\pref(a)\exp(\eta x(a))
\right).
\]

\paragraph{Bounded prior.}
We introduce a prior on the unknown reward means
to lower bound the worst-case regret.
Fix $h\in(0,1]$ and let
$\{r(a):a\in\mathcal A\}$ be independent,
each with density
\begin{equation}
f_h(x)
:=\frac2h\cos^2\left(
\frac{\pi(x-1/2)}h
\right)\one\{x\in I_h\},
\qquad
I_h:=\left[
\frac12-\frac h2,\frac12+\frac h2
\right].
\label{app:minimax:eq:prior}
\end{equation}
Since $h\le1$, the prior is supported on
$[0,1]^K$, consistent with our bandit setting.
The density vanishes at the endpoints of $I_h$,
allowing integration by parts without boundary terms.
Its Fisher information for each reward mean is
\begin{equation}
I_0
:=\int_{I_h}\frac{f_h'(x)^2}{f_h(x)}\,dx
=\frac{4\pi^2}{h^2}.
\label{app:minimax:eq:prior-fisher}
\end{equation}

Let $\mathcal H_{t-1}$ denote the history
of actions, observed rewards, and independent
learner randomization before round $t$,
including the randomization determining $\pi_t$.
For each arm $a\in\mathcal A$, define its
posterior mean by
\[
m_{t-1}(a)
:=\E[r(a)\mid\mathcal H_{t-1}].
\]
Throughout this proof, $\E$ denotes expectation
under the joint distribution of the prior,
reward observations, and algorithmic randomization,
whereas $\E_\nu$ denotes expectation under
a fixed bandit instance $\nu$.

\paragraph{Posterior factorization.}
Although the learner selects actions adaptively,
the action-selection probabilities depend only
on past observations and independent randomization,
not directly on the unknown means.
For any realized history $\mathsf h$ containing
action--reward pairs
$(a_1,R_1),\ldots,(a_{t-1},R_{t-1})$,
its likelihood as a function of $r$ can be
written as
\begin{equation}
L_r(\mathsf h)
=c(\mathsf h)
\prod_{s=1}^{t-1}
\varphi(R_s-r(a_s)),
\label{app:minimax:eq:likelihood}
\end{equation}
where $\varphi$ is the standard normal density
and $c(\mathsf h)$ does not depend on $r$.
The learner's random seed can be included in
$\mathsf h$. By Bayes' rule,
\[
\varrho(r\mid\mathsf h)
\propto
\prod_{a\in\mathcal A}
\left[
f_h(r(a))
\prod_{s\le t-1:a_s=a}
\varphi(R_s-r(a))
\right].
\]
Thus, conditional on the complete history
$\mathcal H_{t-1}$, the coordinates $r(a)$
remain independent.
Moreover, $m_{t-1}(a)\in I_h$ for every arm,
and all conditional cross-covariances vanish.

\paragraph{Posterior variance.}
We next establish a lower bound on the
posterior variance of each reward mean.
Let $\varrho(r,\mathsf h)$ denote the joint
density of $(r,\mathcal H_{t-1})$, where
$\mathsf h$ is a realized history.
Its score with respect to $r(a)$ is
\begin{equation}
\begin{aligned}
S_a(r,\mathsf h)
&:=\partial_{r(a)}
\log\varrho(r,\mathsf h)\\
&=\frac{f_h'(r(a))}{f_h(r(a))}
+\sum_{s=1}^{t-1}
\one\{a_s=a\}(R_s-r(a)).
\end{aligned}
\label{app:minimax:eq:score}
\end{equation}
The first term is the prior score, while
the second is the likelihood score.
The likelihood-score summands form martingale
differences, whose total expected squared
sum is $\E[N_{t-1}(a)]$.
Their cross term with the prior score has
zero expectation. Therefore,
\begin{equation}
\E[S_a^2]
=I_0+\E[N_{t-1}(a)].
\label{app:minimax:eq:score-square}
\end{equation}

Since $m_{t-1}(a)$ is bounded and measurable
with respect to $\mathcal H_{t-1}$,
integration by parts in $r(a)$ gives
\begin{equation}
\E\left[
(m_{t-1}(a)-r(a))S_a
\right]=1.
\label{app:minimax:eq:ibp}
\end{equation}
The boundary term vanishes because $f_h$
is zero at both endpoints of $I_h$.
Moreover, with the history fixed,
the derivative of $m_{t-1}(a)-r(a)$
with respect to $r(a)$ is $-1$.
The integration is justified by the
boundedness of the parameter and posterior
mean and the square-integrability of the score.

Applying Cauchy--Schwarz and
\eqref{app:minimax:eq:score-square} yields
\begin{equation}
\begin{aligned}
\E\left[
\operatorname{Var}(r(a)\mid\mathcal H_{t-1})
\right]
&=\E\left[(m_{t-1}(a)-r(a))^2\right]\\
&\ge
\frac{1}{I_0+\E[N_{t-1}(a)]}.
\end{aligned}
\label{app:minimax:eq:vt}
\end{equation}
This bound holds under adaptive sampling
without conditioning on the random sample count.

\paragraph{From posterior variance to regret.}
We now relate the posterior uncertainty to
the KL-regularized regret.
Conditioning on $\mathcal H_{t-1}$ and using
the definition of $\Psi_\eta$, we have
\begin{align}
\E\left[
\frac1\eta
\KL(\pi_t\mid\pi_{\nu_r,\eta}^\star)
\middle|\mathcal H_{t-1}
\right]&=
\E\left[
\Psi_\eta(r)\mid\mathcal H_{t-1}
\right]
-\Psi_\eta(m_{t-1})
+\frac1\eta
\KL(\pi_t\mid\pi_{\nu_{m_{t-1}},\eta}^\star)
\nonumber\\
&\ge
\E\left[
\Psi_\eta(r)\mid\mathcal H_{t-1}
\right]
-\Psi_\eta(m_{t-1}),
\label{app:minimax:eq:jensen-exact}
\end{align}
where the inequality follows from the
nonnegativity of KL divergence.

To lower bound this difference, we examine
the curvature of $\Psi_\eta$.
For every $x\in I_h^{\mathcal A}$,
the Gibbs policy satisfies
\[
\pi_{\nu_x,\eta}^\star(a)
\ge\frac{\exp(-\eta h)}{K},
\qquad a\in\mathcal A.
\]
Differentiating $\Psi_\eta$ gives
\[
\nabla^2\Psi_\eta(x)
=\eta\left(
\operatorname{diag}(\pi_{\nu_x,\eta}^\star)
-\pi_{\nu_x,\eta}^\star
(\pi_{\nu_x,\eta}^\star)^\top
\right).
\]
For any $v\in\mathbb R^{K}$,
the weighted-variance identity implies
\begin{align}
v^\top\nabla^2\Psi_\eta(x)v
&=\eta\min_{c\in\mathbb R}
\sum_{a\in\mathcal A}
\pi_{\nu_x,\eta}^\star(a)(v(a)-c)^2
\nonumber\\
&\ge
\frac{\eta\exp(-\eta h)}K
\min_{c\in\mathbb R}
\sum_{a\in\mathcal A}(v(a)-c)^2.
\label{app:minimax:eq:hessian}
\end{align}
The bound accounts for the vanishing curvature
when all reward means shift by the same amount.

Applying Taylor's theorem along the segment
between $m_{t-1}$ and $r$, and taking
conditional expectations, we obtain
\begin{equation}
\begin{aligned}
&\E\left[
\frac1\eta
\KL(\pi_t\mid\pi_{\nu_r,\eta}^\star)
\right]\ge
\frac{\eta\exp(-\eta h)}2
\frac{K-1}{K^2}
\sum_{a\in\mathcal A}
\E\left[
\operatorname{Var}
(r(a)\mid\mathcal H_{t-1})
\right],
\end{aligned}
\label{app:minimax:eq:gap}
\end{equation}
where we used posterior factorization to
eliminate the conditional cross-covariances.

Combining this with
\eqref{app:minimax:eq:vt} yields
\begin{align*}
\E\left[
\frac1\eta
\KL(\pi_t\mid\pi_{\nu_r,\eta}^\star)
\right]&\ge
\frac{\eta\exp(-\eta h)(K-1)}{2K^2}
\sum_{a\in\mathcal A}
\frac1{I_0+\E[N_{t-1}(a)]}\\
&\ge
\frac{\eta\exp(-\eta h)(K-1)}
{2(KI_0+t-1)},
\end{align*}
where the second inequality follows from
Cauchy--Schwarz and
$\sum_{a\in\mathcal A}\E[N_{t-1}(a)]=t-1$.

Summing over $t=1,\ldots,T$ and using
the definition of cumulative KL-regularized
regret, we obtain
\begin{align*}
\E\left[
\Reg_{T,\nu_r,\eta}(\Alg)
\right]&\ge
\frac{\eta\exp(-\eta h)(K-1)}2
\sum_{t=1}^T
\frac1{KI_0+t-1}\\
&\ge
\frac{\eta\exp(-\eta h)(K-1)}2
\log\left(1+\frac{T}{KI_0}\right),
\end{align*}
where the final inequality follows by
comparing the harmonic sum with its integral.

Since the prior is supported on a Gaussian
subfamily of $\G_K$, the worst-case expected
regret of any algorithm is at least its
average regret under this prior.
Taking the infimum over algorithms and
substituting $I_0=4\pi^2/h^2$, we conclude that
\begin{equation}
\mathfrak R^\star_{T,K}(\eta)
\ge
\frac{\eta\exp(-\eta h)(K-1)}2
\log\left(
1+\frac{Th^2}{4\pi^2K}
\right).
\label{app:minimax:eq:bayes-general}
\end{equation}

Finally, choose $h=\frac1{\max\{1,\eta\}}$,
so that $\exp(-\eta h)\ge e^{-1}$.
We then have
\begin{equation}
\mathfrak R^\star_{T,K}(\eta)
\ge
\frac{\eta(K-1)}{2e}
\log\left(
1+\frac{T}
{4\pi^2K\max\{1,\eta^2\}}
\right).
\label{app:minimax:eq:explicit-prior}
\end{equation}
Using $K-1\ge K/2$,
$\log(1+x/C)
\ge\frac1C\log(1+x)$,
$C\ge1$ and $x\ge0$,
we conclude that
\[
\mathfrak R^\star_{T,K}(\eta)
\ge
\frac{\eta K}{16\pi^2e}
\log\left(
1+\frac{T}{K\max\{1,\eta^2\}}
\right),
\]
which proves Lemma~\ref{lem:app-minimax-bayes}.

\end{proof}

\begin{proof}[Proof of Lemma~\ref{lem:app-minimax-testing}]
Fix an arbitrary adaptive algorithm and
$1\le t\le T$.
We first apply the standard Gaussian testing
argument for the classical MAB regret lower bound,
then extend it to KL-regularized regret.

\paragraph{Classical MAB lower bound.}
For $d\in[0,1/2]$, consider a Gaussian
instance $\nu_{\mathrm{null}}$ with
$r_{\mathrm{null}}(j)=1/2$ for all $j\in\mathcal A$,
and alternatives $\{\nu_a:a\in\mathcal A\}$ with
\[
r_a(j)=\frac12+d\,\one\{j=a\},
\qquad j\in\mathcal A.
\]

Let $\mathbb P_\nu$ be the law of the first
$t$ observations under $\nu$, including
algorithmic randomization.
By the adaptive KL identity and Pinsker's
inequality,
\[
\begin{aligned}
\KL(\mathbb P_{\nu_{\mathrm{null}}}
\mid\mathbb P_{\nu_a})
&=\frac{d^2}{2}
\E_{\nu_{\mathrm{null}}}[N_t(a)],\\
\|\mathbb P_{\nu_{\mathrm{null}}}
-\mathbb P_{\nu_a}\|_{\mathrm{TV}}
&\le\frac d2
\sqrt{\E_{\nu_{\mathrm{null}}}[N_t(a)]}.
\end{aligned}
\]
Since $N_t(a)\in[0,t]$, we have
\[
\E_{\nu_a}[N_t(a)]
\le
\E_{\nu_{\mathrm{null}}}[N_t(a)]
+\frac{td}{2}
\sqrt{\E_{\nu_{\mathrm{null}}}[N_t(a)]}.
\]
Averaging over $a\in\mathcal A$ and using
$\sum_{a\in\mathcal A}
\E_{\nu_{\mathrm{null}}}[N_t(a)]=t$
gives
\begin{equation}
\frac1K\sum_{a\in\mathcal A}
\E_{\nu_a}[N_t(a)]
\le\frac tK+\frac{td}{2}\sqrt{\frac tK}.
\label{app:minimax:eq:testing-count}
\end{equation}
Therefore, the average classical regret
over the first $t$ rounds satisfies
\begin{equation}
\frac dK\sum_{a\in\mathcal A}
\left(t-\E_{\nu_a}[N_t(a)]\right)
\ge td\left(
1-\frac1K-\frac d2\sqrt{\frac tK}
\right).
\label{app:minimax:eq:classical-lb}
\end{equation}
Choosing
$d=\frac12\min\{1,\sqrt{K/t}\}$
and using $K\ge2$, we obtain the lower bound
$\min\{t,\sqrt{Kt}\}/8$.

\paragraph{From classical to KL-regularized regret.}
For each $\nu_a$, the deterministic policy
selecting arm $a$ yields
\[
J_{\nu_a,\eta}(\pi_{\nu_a,\eta}^\star)
\ge\frac12+d-\frac{\log K}{\eta}.
\]
Moreover, for any $\pi\in\Delta(\mathcal A)$,
\[
J_{\nu_a,\eta}(\pi)
\le\frac12+d\pi(a).
\]
Consequently,
\begin{equation}
\frac1\eta\KL(\pi\mid\pi_{\nu_a,\eta}^\star)
\ge d(1-\pi(a))-\frac{\log K}{\eta}.
\label{app:minimax:eq:transfer}
\end{equation}
Summing over the first $t$ rounds,
taking expectations, and averaging over $a$,
we obtain from \eqref{app:minimax:eq:classical-lb}
\[
\begin{aligned}
&\frac1K\sum_{a\in\mathcal A}
\E_{\nu_a}\left[
\frac1\eta\sum_{s=1}^t
\KL(\pi_s\mid\pi_{\nu_a,\eta}^\star)
\right]\ge
\frac{\min\{t,\sqrt{Kt}\}}8
-\frac{t\log K}{\eta}.
\end{aligned}
\]
Since the subsequent one-round regrets are
nonnegative, the same lower bound applies
to the $T$-round minimax regret.
Taking its positive part completes the proof.
\end{proof}

\subsection{Comparison with the regret lower bound of
\citet{ji2026}}
\label{app:compare-ji}

We first recall the minimax KL-regularized regret lower
bounds claimed by \citet{ji2026}, combining
their Theorem 5.1, Corollary 5.2, and Theorem 5.3.

\begin{theorem}[Lower bounds claimed by \citet{ji2026}]
\label{thm:ji-lower-bound}
Consider KL-regularized stochastic multi-armed bandits
with a uniform reference policy. The following lower
bounds are stated in \citet{ji2026}:
\begin{enumerate}
    \item \textbf{Strong regularization}
    (Theorem 5.3). For $K\ge 2$ and
    $0<\eta\le\sqrt{T/K}$,
    \[
        \mathfrak R^\star_{T,K}(\eta)
        =\Omega\left(
            \eta K\log\frac{T}{\eta^2K}
        \right).
    \]

    \item \textbf{Weak regularization}
    (Theorem 5.1 and Corollary 5.2).
    For $K\ge 9$ and $\eta\ge\sqrt{T/K}$,
    \[
        \mathfrak R^\star_{T,K}(\eta)
        =\Omega\left(
            \frac{\sqrt{KT}}{\log K}
        \right).
    \]
    Moreover, when
    $\eta\ge\sqrt{T\log^2 K/K}$,
    the lower bound improves to
    $\Omega(\sqrt{KT})$.
\end{enumerate}
\end{theorem}

The weak-regularization bounds above agree with
Proposition~\ref{prop:minimax-regret} up to logarithmic
factors. The distinction lies in the strong-regularization regime,
where the lower bound in Theorem 5.3 does not hold
for sufficiently small $\eta$, as we explain below.

Consider the algorithm $\Alg$ that always plays $\pref$.
By the Gibbs variational identity and Hoeffding's lemma,
its expected cumulative regret satisfies
\[
\begin{aligned}
\overline{\Reg}_{T,\nu,\eta}(\Alg)
&= T\left(
    J_{\nu,\eta}(\pi_{\nu,\eta}^\star)
    -J_{\nu,\eta}(\pref)
\right)\\
&= \frac{T}{\eta}
    \log\mathbb{E}_{a\sim\pref}
    \left[\text{exp}(\eta r(a))\right]
    -T\mathbb{E}_{a\sim\pref}[r(a)]\\
&= \frac{T}{\eta}
    \log\mathbb{E}_{a\sim\pref}
    \left[  \text{exp}\Big(\eta(r(a)-\mathbb{E}_{a\sim\pref}[r(a)])\Big)
    \right]\\
&\le \frac{\eta T}{8},
\end{aligned}
\]
where the last inequality follows from Hoeffding's
lemma since $r(a)\in[0,1]$.
Consequently, $\mathfrak R^\star_{T,K}(\eta)\le \eta T/8$.
If the strong-regularization lower bound of \citet{ji2026} above held with
a universal constant $c>0$ for all $\eta>0$, it would imply
$cK\log\frac{T}{\eta^2K}\le\frac{T}{8}$,
which is impossible as $\eta\to0$ with $K,T$ fixed.

This issue is also reflected in the proof of
\citet{ji2026}. In their Appendix C.2,
they set $\alpha=2\log 2/\eta$ and construct a
Bayesian prior with reward means supported on
$[1/2-\alpha,1/2+\alpha]$.
For $\eta<4\log 2$, this construction violates
the bounded-mean assumption $r(a)\in[0,1]$.

In contrast, Proposition~\ref{prop:minimax-regret} establishes
\[
    \mathfrak R^\star_{T,K}(\eta)
    =\Omega\left(
        \min\left\{
            \eta K,\frac{\sqrt{KT}}{\log K}
        \right\}
    \right)
\]
with universal constants for all $\eta>0$.

\section{Proofs for Section~\ref{sec:lower}}
\label{app:frontier}
For any reward vector $u$ or $r$, let $\nu_u$ or $\nu_r$, respectively, denote the independent unit-variance
Gaussian instance with that mean vector. Capacities and Gibbs policies
depend only on the means, so optimizing over $r\in[0,1]^K$ is equivalent
to optimizing those quantities over $\nu\in\G_K$. When using transcript
laws below we specify the Gaussian subfamily explicitly. Write
$Z_\eta(u)=\sum_a\pref(a)e^{\eta u(a)}$,
$r_{\max}=\max_a r(a)$, and, for Gaussian experiments,
$P_r=P_{\nu_r}$ and $\E_r=\E_{\nu_r}$.
The mean-indexed targets $\tau_r$ and $\loss_r$ mean
$\tau_{\nu_r}$ and $\loss_{\nu_r}$; these targets themselves depend only
on the means, not on the noise law.

\subsection{Proof of Theorem~\ref{thm:lower}}
\label{app:lower}

\begin{proof}[Proof of Theorem~\ref{thm:lower}]

Fix any algorithm $\Alg$ satisfying the
uniform regret budget $R$ and any estimator
$\widehat\tau$.
Consider an arbitrary Gaussian instance
$\nu\in\G_K$ with independent
$\mathcal N(r(a),1)$ reward streams,
where $r\in[0,1]^\mathcal{A}$ is its mean reward vector.
Define $\bar\pi
:=\frac1T\sum_{t=1}^T\E_\nu[\pi_t]$.
By convexity of KL divergence and the definition of the KL-regularized regret \eqref{eq:regret}, we have
\begin{equation}
\begin{aligned}
\KL(\bar\pi\mid\pi_{\nu,\eta}^\star)
&\le\frac1T\sum_{t=1}^T
\E_\nu\left[
\KL(\pi_t\mid\pi_{\nu,\eta}^\star)
\right]\\
&\le\frac{\eta R}{T}.
\end{aligned}
\label{app:eq:average-feasible}
\end{equation}
Thus, $\bar\pi$ is feasible for the capacity
program defining $N_{\nu,\eta}(R)$.
Choose $a\in\arg\min_{j\in\mathcal A}
\E_\nu[N_T(j)]$,
with deterministic tie-breaking.
Since $T\bar\pi(a)=\E_\nu[N_T(a)]$ for all $a \in \mathcal{A}$,
we obtain
\[
\E_\nu[N_T(a)]
=T\min_{j\in\mathcal A}\bar\pi(j)
\le N_{\nu,\eta}(R).
\]

Next, set $h=\frac1{2\sqrt{1+N_{\nu,\eta}(R)}}$
and construct an alternative Gaussian
instance $\nu'$ with mean vector
$r'=r+\sigma h e_a$, where $e_a\in\mathbb R^\mathcal{A}$
is the standard basis vector corresponding
to arm $a$, and $\sigma=1$ if $r(a)\le1/2$
and $\sigma=-1$ otherwise.
Since $h\le1/2$, both $r$ and $r'$
belong to $[0,1]^\mathcal{A}$.
The alternative depends only on the fixed
algorithm and base instance, not on the
realized observations.

Let $\mathbb P_\nu$ and $\mathbb P_{\nu'}$
denote the corresponding transcript laws,
including independent algorithmic and
estimator randomization.
Under adaptive sampling, the action kernels
cancel in the likelihood ratio.
The KL chain rule for Gaussian observations
therefore yields
\begin{equation}
\begin{aligned}
\KL(\mathbb P_\nu\mid\mathbb P_{\nu'})
&=\frac12\sum_{j\in\mathcal A}
(r(j)-r'(j))^2
\E_\nu[N_T(j)]\\
&=\frac{h^2}{2}\E_\nu[N_T(a)]\\
&\le
\frac{N_{\nu,\eta}(R)}
{8(1+N_{\nu,\eta}(R))}
\\&\le\frac18.
\end{aligned}
\label{app:eq:trajectory}
\end{equation}

For any $j\ne a$, the policy contrast
between the deterministic policies
$e_a$ and $e_j$ differs by exactly $h$
under $\nu$ and $\nu'$.
By the standard two-point testing inequality
and Pinsker's inequality,
\[
\begin{aligned}
\max\left\{
\E_\nu[\loss_\nu(\widehat\tau)],
\E_{\nu'}[\loss_{\nu'}(\widehat\tau)]
\right\}
&\ge
\frac h4\left(
1-\|\mathbb P_\nu
-\mathbb P_{\nu'}\|_{\mathrm{TV}}
\right)\\
&\ge\frac{3h}{16},
\end{aligned}
\]
where the last inequality follows from
$\KL(\mathbb P_\nu\mid\mathbb P_{\nu'})
\le1/8$.
Since the uniform contrast loss dominates
the error of this particular contrast,
we conclude that
\begin{equation}
\sup_{\widetilde\nu\in\G_K}
\E_{\widetilde\nu}
[\loss_{\widetilde\nu}(\widehat\tau)]
\ge
\frac{3}{32\sqrt{1+N_{\nu,\eta}(R)}}.
\label{app:eq:base-lower}
\end{equation}

The bound holds for every Gaussian
instance $\nu$ with mean vector
$r\in[0,1]^\mathcal{A}$.
Since $N_{\nu,\eta}(R)$ depends only on
the reward means, and every mean vector
is represented by a Gaussian instance,
we obtain
\[
\sup_{\widetilde\nu\in\G_K}
\E_{\widetilde\nu}
[\loss_{\widetilde\nu}(\widehat\tau)]
\ge
\frac{3}{32\sqrt{1+N_{\star,\eta}(R)}}.
\]
Finally, taking the infimum over all
budget-feasible algorithms and estimators
proves
\[
\F_\eta(R)
\ge
\frac{3}{32\sqrt{1+N_{\star,\eta}(R)}}.
\]
If no algorithm satisfies the regret
constraint, then $\F_\eta(R)=+\infty$
by definition, so the result also holds
in this case.
\end{proof}

\subsection{Proof of Proposition~\ref{prop:robust-floor}}
\label{app:projection}

\begin{proposition}[Scalar robust-floor reduction]
\label{prop:robust-floor}
The following statements hold.
\begin{enumerate}
\item[(i)] For any full-support $q\in\Delta(\mathcal A)$
and $\ell\in[0,1/K]$, the projection $P_\ell(q)$ defined in \eqref{eq:projection-definition}
exists uniquely and satisfies
\begin{equation}
P_\ell(q)(a)=\max\{\ell,\gamma q(a)\},
\qquad
\sum_{a\in\mathcal A}\max\{\ell,\gamma q(a)\}=1,
\quad 0<\gamma\le1.
\label{eq:projection}
\end{equation}

\item[(ii)] The function $H_\eta$ defined in
\eqref{eq:capacity-cost} is continuous, nondecreasing,
and convex on $[0,1/K]$. Moreover,
\begin{equation}
N_{\star,\eta}(R)
=
T\max\left\{
\ell\in[0,1/K]:
H_\eta(\ell)\le\frac{\eta R}{T}
\right\}.
\label{eq:scalar-capacity}
\end{equation}
\end{enumerate}
\end{proposition}

\begin{proof}[Proof of Proposition~\ref{prop:robust-floor}]
\noindent\textbf{(i)}
For $\ell\in[0,1/K]$, the feasible set in
\eqref{eq:projection-definition} is nonempty,
compact, and convex. Since $q$ has full support,
$\KL(\cdot\mid q)$ is continuous and strictly convex
on the simplex, so $P_\ell(q)$ exists uniquely.

Suppose first that $0\le\ell<1/K$. The equation $\sum_{a\in\mathcal A}
\max\{\ell,\gamma q(a)\}=1$
has a unique solution $\gamma\in(0,1]$.
Indeed, its left-hand side is $K\ell<1$ at
$\gamma=0$, is at least one at $\gamma=1$,
and is continuous and strictly increasing
whenever it exceeds $K\ell$.

Set $\pi(a)=\max\{\ell,\gamma q(a)\}$.
On coordinates with $\pi(a)>\ell$, the KL
gradient equals $1+\log\gamma$.
On constrained coordinates, its excess over
this value is
\[
\mu_a=\log\frac{\ell}{\gamma q(a)}\ge0.
\]
For $\ell=0$, all coordinates are free.
By convexity, for every feasible policy $p$,
\[
\begin{aligned}
\KL(p\mid q)-\KL(\pi\mid q)
&\ge
\sum_{a\in\mathcal A}
\left(1+\log\frac{\pi(a)}{q(a)}\right)
(p(a)-\pi(a))\\
&=
\sum_{a:\pi(a)=\ell}
\mu_a(p(a)-\ell)
\ge0,
\end{aligned}
\]
where the equality uses
$\sum_{a\in\mathcal A}(p(a)-\pi(a))=0$.
Thus $\pi=P_\ell(q)$.

At $\ell=1/K$, the feasible set consists only
of the uniform distribution, which satisfies
\eqref{eq:projection} for any
$0<\gamma\le1/(K\max_{a\in\mathcal A}q(a))$.
Hence the projection is unique, although
$\gamma$ need not be unique.

\medskip
\noindent\textbf{(ii)}
For fixed full-support $q$, we first show that
$\KL(P_\ell(q)\mid q)$ is nondecreasing in $\ell$.
For any $0\le\ell_1\le\ell_2\le1/K$, the feasible
set defining $P_{\ell_2}(q)$ is contained in that
defining $P_{\ell_1}(q)$. Hence,
\[
\KL(P_{\ell_1}(q)\mid q)
\le \KL(P_{\ell_2}(q)\mid q).
\]

Next, we prove convexity in $\ell$.
For any $\ell_1,\ell_2\in[0,1/K]$ and
$\alpha\in[0,1]$, let
$\pi_i=P_{\ell_i}(q)$ and
$\ell=\alpha\ell_1+(1-\alpha)\ell_2$.
Since $\pi_i(a)\ge\ell_i$ for every $a$,
the policy $\alpha\pi_1+(1-\alpha)\pi_2$
is feasible for the projection at floor $\ell$.
By the optimality of $P_\ell(q)$ and
convexity of KL in its first argument,
\[
\begin{aligned}
\KL(P_\ell(q)\mid q)
&\le
\KL(\alpha\pi_1+(1-\alpha)\pi_2\mid q)\\
&\le
\alpha\KL(P_{\ell_1}(q)\mid q)
+(1-\alpha)\KL(P_{\ell_2}(q)\mid q).
\end{aligned}
\]
Thus, $\KL(P_\ell(q)\mid q)$ is convex in $\ell$ for every fixed
full-support $q$.

We next establish joint continuity of the
projection cost. Let
$(\ell_n,q_n)\to(\ell,q)$, where $q_n$ and $q$
have full support, and write
$\pi_n=P_{\ell_n}(q_n)$.
Compactness and continuity of KL imply
\[
\liminf_{n\to\infty}\KL(\pi_n\mid q_n)
\ge\KL(P_\ell(q)\mid q),
\]
since every subsequential limit of $\pi_n$
is feasible at $\ell$.
For the reverse inequality, set $\pi=P_\ell(q)$.
If $\ell<1/K$, define
\[
\widetilde\pi_n=
\begin{cases}
\pi, & \ell_n\le\ell,\\[2mm]
(1-\alpha_n)\pi+\alpha_n\mathbf u,
& \ell_n>\ell,
\end{cases}
\qquad
\alpha_n=\frac{\ell_n-\ell}{1/K-\ell},
\]
where $\mathbf u$ denotes the uniform policy.
Then $\widetilde\pi_n$ is feasible at $\ell_n$
and converges to $\pi$. Therefore,
\[
\begin{aligned}
\limsup_{n\to\infty}\KL(\pi_n\mid q_n)
&\le
\lim_{n\to\infty}
\KL(\widetilde\pi_n\mid q_n)\\
&=\KL(P_\ell(q)\mid q).
\end{aligned}
\]
When $\ell=1/K$, every feasible sequence
converges to the uniform policy, so
continuity follows directly.

Since $\pi_{\nu,\eta}^\star$ depends continuously
on the mean reward vector $r_\nu$ and has full
support, and every $r\in[0,1]^K$ is attainable
by an instance in $\mathcal G_K$, joint
continuity and compactness of $[0,1]^K$
imply that the supremum defining $H_\eta$
is attained and that $H_\eta$ is continuous.
Moreover, as a pointwise supremum of
nondecreasing convex functions, $H_\eta$
is also nondecreasing and convex.

We now prove \eqref{eq:scalar-capacity}.
Fix any $\ell\in[0,1/K]$ and
$\nu\in\mathcal G_K$.
By the definition of the instance capacity
in \eqref{eq:instance-capacity},
$N_{\nu,\eta}(R)\ge T\ell$ holds if and only if
there exists a policy satisfying both the
common-floor constraint and the KL budget.
Since the capacity maximization is attained,
and $P_\ell(\pi_{\nu,\eta}^\star)$ minimizes
KL divergence among all policies satisfying
the common-floor constraint, we obtain
\[
\begin{aligned}
N_{\nu,\eta}(R)\ge T\ell
&\iff
\exists\,\pi\in\Delta(\mathcal A):
\min_{a\in\mathcal A}\pi(a)\ge\ell,\\
&\hspace{12mm}
\KL(\pi\mid\pi_{\nu,\eta}^\star)
\le\frac{\eta R}{T}\\
&\iff
\KL\!\left(
P_\ell(\pi_{\nu,\eta}^\star)
\mid\pi_{\nu,\eta}^\star
\right)
\le\frac{\eta R}{T}.
\end{aligned}
\]

By the definition
$N_{\star,\eta}(R)=
\inf_{\nu\in\mathcal G_K}N_{\nu,\eta}(R)$,
the robust capacity is at least $T\ell$
if and only if every instance capacity
is at least $T\ell$.
Using the preceding equivalence and the
definition of $H_\eta$,
we therefore have
\[
\begin{aligned}
N_{\star,\eta}(R)\ge T\ell
&\iff
N_{\nu,\eta}(R)\ge T\ell
\quad\text{for all }\nu\in\mathcal G_K\\
&\iff
H_\eta(\ell)\le\frac{\eta R}{T}.
\end{aligned}
\]

Thus, the set of floors satisfying
$H_\eta(\ell)\le\eta R/T$ is exactly
$\left[0,\frac{N_{\star,\eta}(R)}{T}\right]$,
where we use
$0\le N_{\star,\eta}(R)\le T/K$.
Since $H_\eta$ is continuous and $H_\eta(0)=0$,
this set is nonempty and compact.
Taking its maximum yields
\[
N_{\star,\eta}(R)
=
T\max\left\{
\ell\in[0,1/K]:
H_\eta(\ell)\le\frac{\eta R}{T}
\right\},
\]
which proves \eqref{eq:scalar-capacity}.

\end{proof}

\subsection{Proof of Proposition~\ref{prop:vertices}}
\label{app:vertices-proof}

\begin{proof}[Proof of Proposition~\ref{prop:vertices}]
We show that, with all other reward coordinates fixed,
the projection cost is first nonincreasing and then
nondecreasing in each coordinate. Its maximum is
therefore attained at an endpoint of each coordinate.

Fix $\ell\in[0,1/K]$. For any $r\in[0,1]^\mathcal{A}$,
let $\nu_r\in\mathcal G_K$ be an instance with
mean reward vector $r$. By the Gibbs policy formula,
\[
\begin{aligned}
&\KL\left(
P_\ell(\pi_{\nu_r,\eta}^\star)
\mid\pi_{\nu_r,\eta}^\star
\right)=
\log Z_{\nu_r,\eta}
+
\min_{\substack{\pi\in\Delta(\mathcal A)\\
\min_{a\in\mathcal A}\pi(a)\ge\ell}}
\left\{
\KL(\pi\mid\pref)
-\eta\sum_{a\in\mathcal A}\pi(a)r(a)
\right\}.
\end{aligned}
\]

Fix a coordinate $j\in\mathcal A$ and consider
$h>0$ such that $r+he_j\in[0,1]^K$,
where $e_j$ is the $j$-th standard basis vector.
Evaluating the minimization at
$P_\ell(\pi_{\nu_r,\eta}^\star)$ and
$P_\ell(\pi_{\nu_{r+he_j},\eta}^\star)$,
respectively, gives
\[
\begin{aligned}
&\frac{\log Z_{\nu_{r+he_j},\eta}
-\log Z_{\nu_r,\eta}}{h}
-\eta P_\ell(\pi_{\nu_{r+he_j},\eta}^\star)(j)
\\
&\le
\frac{
\KL\left(
P_\ell(\pi_{\nu_{r+he_j},\eta}^\star)
\mid\pi_{\nu_{r+he_j},\eta}^\star
\right)
-
\KL\left(
P_\ell(\pi_{\nu_r,\eta}^\star)
\mid\pi_{\nu_r,\eta}^\star
\right)
}{h}\\
&\le
\frac{\log Z_{\nu_{r+he_j},\eta}
-\log Z_{\nu_r,\eta}}{h}
-\eta P_\ell(\pi_{\nu_r,\eta}^\star)(j).
\end{aligned}
\]
The analogous bounds with reversed order hold
for $h<0$. Since the KL projection optimizer
is unique and continuous in its reference policy,
letting $h\to0$ yields
\[
\begin{aligned}
&\frac{\partial}{\partial r(j)}
\KL\left(
P_\ell(\pi_{\nu_r,\eta}^\star)
\mid\pi_{\nu_r,\eta}^\star
\right)=
\eta\left(
\pi_{\nu_r,\eta}^\star(j)
-
P_\ell(\pi_{\nu_r,\eta}^\star)(j)
\right).
\end{aligned}
\]
At the endpoints of $[0,1]$, the derivative
is understood in the one-sided sense.
The formula remains valid across changes
in the active set of the projection.

By Proposition~\ref{prop:robust-floor},
\[
P_\ell(\pi_{\nu_r,\eta}^\star)(j)
=
\max\{\ell,\gamma\pi_{\nu_r,\eta}^\star(j)\},
\qquad 0<\gamma\le1.
\]
If $\pi_{\nu_r,\eta}^\star(j)<\ell$,
the projection fixes this coordinate at $\ell$,
so the derivative is negative.
Otherwise,
$P_\ell(\pi_{\nu_r,\eta}^\star)(j)
\le\pi_{\nu_r,\eta}^\star(j)$,
and the derivative is nonnegative.

With all other reward coordinates fixed,
$\pi_{\nu_r,\eta}^\star(j)$ increases strictly
with $r(j)$, since
\[
\frac{\partial}{\partial r(j)}
\pi_{\nu_r,\eta}^\star(j)
=
\eta\pi_{\nu_r,\eta}^\star(j)
\left(1-\pi_{\nu_r,\eta}^\star(j)\right)>0.
\]
Hence, as $r(j)$ increases, the derivative
of the projection cost can change sign only
from negative to nonnegative.
Each coordinate section is therefore first
nonincreasing and then nondecreasing,
with either phase possibly empty.
Its maximum over $r(j)\in[0,1]$
is attained at an endpoint (i.e., 0 or 1).

Starting from any $r\in[0,1]^\mathcal{A}$,
replace its coordinates successively by
maximizing endpoints. The projection cost
never decreases, and the resulting vector
belongs to $\{0,1\}^\mathcal{A}$.
Since the projection cost is continuous
in $r$ and $[0,1]^\mathcal{A}$ is compact,
\[
\begin{aligned}
&\max_{r\in[0,1]^\mathcal{A}}
\KL\left(
P_\ell(\pi_{\nu_r,\eta}^\star)
\mid\pi_{\nu_r,\eta}^\star
\right)=
\max_{r\in\{0,1\}^\mathcal{A}}
\KL\left(
P_\ell(\pi_{\nu_r,\eta}^\star)
\mid\pi_{\nu_r,\eta}^\star
\right).
\end{aligned}
\]
This proves \eqref{eq:binary-global-search}.
\end{proof}

\subsection{Steps for Computing \texorpdfstring{$N_{\star,\eta}(R)$}{the Robust Information Capacity}}
\label{app:capacity-computation}

The detailed procedure for computing
$N_{\star,\eta}(R)$ is given in Algorithm \ref{alg:exact-capacity}.
For each binary reward vector, the
common-floor KL projection is computed
by sorting the Gibbs probabilities.
Specifically, for a full-support policy
$q$ and $\ell<1/K$, sort its probabilities
as $q(j_1)\le\cdots\le q(j_K)$.
For $m=0,\ldots,K-1$, define $\gamma_m =
\frac{1-m\ell}{\sum_{i=m+1}^{K}q(j_i)}$.
Choose $m$ such that
$\gamma_m q(j_m)\le\ell
\le\gamma_m q(j_{m+1})$,
where the first inequality is omitted
when $m=0$.
Then $P_\ell(q)(j)=\max\{\ell,\gamma_m q(j)\}$.
For $\ell=1/K$, the projection is uniform.

Algorithm~\ref{alg:exact-capacity} first
enumerates $2^K$ binary reward vectors
and sorts their corresponding Gibbs
probabilities, requiring
$O(2^K K\log K)$ operations.
For each bisection step, the KL projection
and its cost can be evaluated in $O(K)$
operations per reward vector using the
precomputed sorted probabilities.
Since bisection requires
$O(1+\log(1/(K\varepsilon)))$ iterations
for $0<\varepsilon<1/K$, the total
real-arithmetic complexity is
\[
O\left(
2^K K\left[
\log K+1+\log\frac{1}{K\varepsilon}
\right]
\right).
\]
The returned value approximates
$N_{\star,\eta}(R)$ from below with
absolute error at most $T\varepsilon$.

\begin{algorithm}[t]
\caption{Computation of the Robust Information Capacity}
\label{alg:exact-capacity}
\begin{algorithmic}[1]
\Require $K,T,\eta,R,\pref$, tolerance
$0<\varepsilon<1/K$
\For{each $r\in\{0,1\}^K$}
    \State Compute
    $q_r(j)=
    \frac{\pref(j)\exp(\eta r(j))}
    {\sum_{a\in\mathcal A}\pref(a)\exp(\eta r(a))}$
    for all $j\in\mathcal A$
    \State Sort the probabilities of $q_r$
\EndFor
\State Set $\ell_{\mathrm{lo}}=0$ and
$\ell_{\mathrm{hi}}=1/K$
\While{$\ell_{\mathrm{hi}}-\ell_{\mathrm{lo}}>\varepsilon$}
    \State $\ell=(\ell_{\mathrm{lo}}+\ell_{\mathrm{hi}})/2$
    \For{each $r\in\{0,1\}^K$}
        \State Compute $\gamma$ using the sorted
        probabilities and the formula above
        \State Set
        $p_r(j)=\max\{\ell,\gamma q_r(j)\}$
        for all $j\in\mathcal A$
         \State Compute $D_r=\KL(p_r\mid q_r)$
    \EndFor
    \State Set $H=\max_{r\in\{0,1\}^K}D_r$
    \If{$H\le\eta R/T$}
        \State $\ell_{\mathrm{lo}}=\ell$
    \Else
        \State $\ell_{\mathrm{hi}}=\ell$
    \EndIf
\EndWhile
\State \Return $T\ell_{\mathrm{lo}}$
\end{algorithmic}
\end{algorithm}

\subsection{Proof of Proposition~\ref{thm:endpoints}}
\label{app:endpoints}

\begin{proof}[Proof of Proposition~\ref{thm:endpoints}]
\noindent\textbf{(i)}
We first consider $\eta \rightarrow 0$.
For any $r\in[0,1]^\mathcal{A}$, the Gibbs normalization
satisfies $1\le Z_{\nu_r,\eta}\le \text{exp}(\eta)$.
Consequently, for every $a\in\mathcal A$,
\[
\text{exp}(-\eta)\pref(a)
\le \pi_{\nu_r,\eta}^\star(a)
\le \text{exp}(\eta)\pref(a).
\]
Since the Gibbs policy itself satisfies the
KL constraint for every $R\ge0$, we have $N_{\star,\eta}(R)
\ge T \text{exp}(-\eta)\pi_{\min}$.

For the reverse bound, consider any
$\nu_r\in\mathcal G_K$ and any policy
$\pi\in\Delta(\mathcal A)$ satisfying $\KL(\pi\mid\pi_{\nu_r,\eta}^\star)
\le\frac{\eta R}{T}$.
By Pinsker's inequality,
\[
\begin{aligned}
|\pi(a)-\pi_{\nu_r,\eta}^\star(a)|
&\le
\|\pi-\pi_{\nu_r,\eta}^\star\|_{\mathrm{TV}}\\
&\le
\sqrt{\frac{\eta R}{2T}}.
\end{aligned}
\]
Choose an arm $a_0\in\mathcal A$ such that
$\pref(a_0)=\pi_{\min}$.
Using the Gibbs bound above, we obtain
\[
\begin{aligned}
\min_{a\in\mathcal A}\pi(a)
&\le\pi(a_0)\\
&\le\pi_{\nu_r,\eta}^\star(a_0)
+\sqrt{\frac{\eta R}{2T}}\\
&\le \text{exp}(\eta)\pi_{\min}
+\sqrt{\frac{\eta R}{2T}}.
\end{aligned}
\]
Maximizing over feasible policies and
taking the infimum over instances gives
\[
T \text{exp}(-\eta)\pi_{\min}
\le N_{\star,\eta}(R)
\le T \text{exp}(\eta)\pi_{\min}
+\sqrt{\frac{\eta RT}{2}}.
\]
Since $T$, $R$, and $\pref$ are fixed,
both bounds converge to $T\pi_{\min}$
as $\eta\rightarrow0$. Hence,
\[
\lim_{\eta\rightarrow0}N_{\star,\eta}(R)
=T\pi_{\min}.
\]

\medskip

\noindent\textbf{(ii)}
We next consider $\eta\to\infty$.
We first compare KL-regularized regret
with non-regularized regret.
For any $\nu\in\G_K$ and
$\pi\in\Delta(\mathcal A)$,
the Gibbs variational identity gives
\[
\begin{aligned}
&\frac1\eta
\KL(\pi\mid\pi_{\nu,\eta}^\star)
-\left(
r_{\max}-\sum_{j\in\mathcal A}
\pi(j)r(j)
\right)=
\frac1\eta\log Z_{\nu,\eta}
-r_{\max}
+\frac1\eta\KL(\pi\mid\pref),
\end{aligned}
\]
where $r_{\max}=\max_{j\in\mathcal A}r(j)$.
Since
\[
r_{\max}
-\frac{\log(1/\pi_{\min})}{\eta}
\le
\frac1\eta\log Z_{\nu,\eta}
\le r_{\max}
\]
and
$0\le\KL(\pi\mid\pref)
\le\log(1/\pi_{\min})$,
we obtain
\[
\left|
\frac{T}{\eta}
\KL(\pi\mid\pi_{\nu,\eta}^\star)
-
T\left(
r_{\max}-\sum_{j\in\mathcal A}
\pi(j)r(j)
\right)
\right|
\le
\frac{T\log(1/\pi_{\min})}{\eta}.
\]
Thus, the two regret costs converge
uniformly as $\eta\to\infty$.

We now use this uniform comparison to bound $N_{\star,\eta}(R)$.
Fix any $\delta>0$ and sufficiently large
$\eta$ so that the two regret costs differ
by at most $\delta$.
For the lower bound, fix any
$r\in[0,1]^{\mathcal A}$ and an optimal arm
$a^\star\in\arg\max_{j\in\mathcal A}r(j)$.
For any $\ell\in[0,1/K]$, the policy
\[
\pi(j)=\ell+(1-K\ell)\one\{j=a^\star\}
\]
has minimum probability $\ell$ and classical
regret cost at most $T(K-1)\ell$.
Thus, when $R\ge\delta$, choosing
$\ell=\min\left\{
\frac1K,\frac{R-\delta}{T(K-1)}
\right\}$
ensures that the KL regret cost is at most
$R$. Since this construction applies to
every reward vector, we obtain
\[
N_{\star,\eta}(R)\ge
\min\left\{
\frac TK,\frac{(R-\delta)_+}{K-1}
\right\},
\]
where the case $R<\delta$ follows from
the trivial bound $N_{\star,\eta}(R)\ge0$.

For the upper bound, consider an instance
with one arm of mean one and all others
of mean zero.
Any policy with minimum probability $\ell$
incurs classical regret cost at least
$T(K-1)\ell$.
Hence, any policy satisfying the KL
regret budget $R$ must satisfy
$T(K-1)\ell\le R+\delta$.
Since the robust capacity takes the
infimum over instances, this implies
\[
N_{\star,\eta}(R)\le
\min\left\{
\frac TK,\frac{R+\delta}{K-1}
\right\}.
\]

Combining the two bounds and taking
$\eta\to\infty$ followed by
$\delta\rightarrow0$, we conclude that
\[
\lim_{\eta\to\infty}N_{\star,\eta}(R)
=
\min\left\{
\frac TK,\frac{R}{K-1}
\right\}.
\]
\end{proof}

\section{Proofs for Section~\ref{sec:main}: KL-Calibrated UCB}
\label{app:algorithm}

\subsection{Proof of Theorem~\ref{thm:upper}}
\label{app:exact}

We first state two auxiliary lemmas: the first
relates local KL calibration to robust coverage,
and the second bounds learning regret and
adaptive inference error. We then prove
Theorem~\ref{thm:upper} before establishing the lemmas.

\begin{lemma}[Pathwise capacity comparison]
\label{lem:dynamic-floor}
For any full-support $q\in\Delta(\mathcal A)$, define
\begin{equation}
\Lambda_R(q)
:=\max\left\{\ell\in[0,1/(2K)]:
\KL(P_\ell(q)\mid q)\le\frac{\eta R}{4T}\right\}.
\label{app:eq:local-maximum}
\end{equation}
For every Gibbs policy corresponding to a
reward vector in $[0,1]^\mathcal A$,
\begin{equation}
\Lambda_R(q)\ge\frac{N_{\star,\eta}(R)}{4T},
\qquad
\KL(P_{\Lambda_R(q)}(q)\mid q)
\le\frac{\eta R}{4T}.
\label{app:eq:pathwise-capacity}
\end{equation}
Moreover, Algorithm~\ref{alg:bisection} returns a feasible
floor $\ell_t\ge\Lambda_R(\widehat\pi_t)/2$.
Consequently, Algorithm~\ref{alg:dynamic} satisfies,
for all $a\in\mathcal A$ and $t\in[T]$,
\[
\pi_t(a)\ge\frac{N_{\star,\eta}(R)}{8T},
\qquad
\frac1\eta\sum_{t=1}^T
\KL(\pi_t\mid\widehat\pi_t)\le\frac R4
\]
almost surely.
\end{lemma}

\begin{lemma}[Learning cost and adaptive inference]
\label{lem:learning-inference}
Consider the optimistic Gibbs policies
$\widehat\pi_t$ of Eqs.~\eqref{eq:optimistic-scores}--\eqref{eq:optimistic-gibbs} and
any predictable floors
$0\le\ell_t\le1/(2K)$, with
$\pi_t=P_{\ell_t}(\widehat\pi_t)$.
Then the expected cumulative regret satisfies
\begin{equation}
\sup_{\nu\in\G_K}
\overline{\Reg}_{T,\nu,\eta}(\Alg)
\le B_{T,K}(\eta)
+\frac{2}{\eta}\sup_{\nu\in\G_K}
\E_\nu\left[\sum_{t=1}^T\KL(\pi_t\mid\widehat\pi_t)\right].
\label{app:eq:learning-bound}
\end{equation}
If, in addition, $\pi_t(a)\ge\ell$ almost
surely for every arm and round, where $\ell$
is deterministic and uniform over instances,
the final estimator of Algorithm~\ref{alg:dynamic} satisfies
\begin{equation}
\sup_{\nu\in\G_K}
\E_\nu[\loss_\nu(\widehat\tau)]
= O\Bigg(\min\left\{1,
\sqrt{\frac{\log(2K)}{1+T\ell}}
\right\}\Bigg).
\label{app:eq:adaptive-inference}
\end{equation}
\end{lemma}

\begin{proof}[Proof of Theorem~\ref{thm:upper}]
By Lemma~\ref{lem:dynamic-floor}, Algorithm~\ref{alg:dynamic} satisfies,
for all $a\in\mathcal{A}$ and $t\in[T]$,
\[
\pi_t(a)\ge\frac{N_{\star,\eta}(R)}{8T},
\qquad
\frac1\eta\sum_{t=1}^T
\KL(\pi_t\mid\widehat\pi_t)\le\frac R4
\]
almost surely. Lemma~\ref{lem:learning-inference}
therefore yields
\[
\sup_{\nu\in\G_K}
\overline{\Reg}_{T,\nu,\eta}(\Alg)
\le B_{T,K}(\eta)+\frac R2.
\]
Its inference bound applies with
$\ell=N_{\star,\eta}(R)/(8T)$, giving
\[
\sup_{\nu\in\G_K}
\E_\nu[\loss_\nu(\widehat\tau)]
=O\left(\min\left\{1,
\sqrt{\frac{\log K}{1+N_{\star,\eta}(R)}}
\right\}\right).
\]
This proves both guarantees.
\end{proof}

\begin{proof}[Proof of Lemma~\ref{lem:dynamic-floor}]
\textbf{Capacity comparison.}
Fix any $u\in[0,1]^\mathcal A$ and let $q$
be its Gibbs policy. Write
$\ell^\star=N_{\star,\eta}(R)/T$. By the robust capacity
characterization in
Eq.~\eqref{eq:capacity-computation},
\[
\KL(P_{\ell^\star}(q)\mid q)\le\frac{\eta R}{T}.
\]
Set
$\widetilde p=3q/4+P_{\ell^\star}(q)/4$.
Every coordinate of $\widetilde p$ is at
least $\ell^\star/4$. Hence, by optimality of the
KL projection and convexity of KL,
\[
\begin{aligned}
\KL(P_{\ell^\star/4}(q)\mid q)
&\le\KL(\widetilde p\mid q)\\
&\le\frac14\KL(P_{\ell^\star}(q)\mid q)
\\&\le\frac{\eta R}{4T}.
\end{aligned}
\]
Since $\ell^\star\le1/K$, the floor $\ell^\star/4$
belongs to the search interval in
\eqref{app:eq:local-maximum}, proving
\eqref{app:eq:pathwise-capacity}.

\paragraph{Bisection and predictability.}
By Proposition~\ref{prop:robust-floor},
the projection cost is continuous and
nondecreasing in $\ell$, so the maximum in
\eqref{app:eq:local-maximum} exists.
Algorithm~\ref{alg:bisection} initializes a
positive feasible lower endpoint and maintains
a feasible bracket around $\Lambda_R(q)$.
Since the bracket width halves at each iteration,
the stopping condition
$\ell_{\mathrm{hi}}\le 2\ell_{\mathrm{lo}}$
is reached in finite time.
Thus, the returned floor is feasible and
at least $\Lambda_R(q)/2$, including the
zero-budget and feasible-cap cases.

Moreover, continuity of the projection cost
ensures that the bisection comparisons are
measurable. Since the algorithm terminates
after finitely many iterations, $\pi_t$ is
predictable. As the optimistic scores lie in
$[0,1]^\mathcal A$, the capacity comparison
applies to $\widehat\pi_t$ on every history.
Consequently, for every $a\in\mathcal A$ and
$t\in[T]$,
\[
\pi_t(a)\ge
\frac{N_{\star,\eta}(R)}{8T},
\qquad
\KL(\pi_t\mid\widehat\pi_t)
\le \frac{\eta R}{4T}.
\]
\end{proof}

\begin{proof}[Proof of Lemma~\ref{lem:learning-inference}]
Fix any $\nu\in\G_K$ with reward mean vector
$r$. We first establish the expected regret
bound and then prove the uniform inference
error bound. All expectations below are
taken under $\nu$.

\paragraph{Confidence event and domination.} 
Recall
that $\delta=(T+1)^{-3}$ and
$L=\log(2KT/\delta)$.
Since $\ell_t\le1/(2K)$, the projection
formula gives $1=\sum_a\max\{\ell_t,\gamma\widehat\pi_t(a)\}
\le K\ell_t+\gamma$, so $\gamma\ge1-K\ell_t\ge1/2$.
Consequently, $\widehat\pi_t(a)\le2\pi_t(a)$
for all $a$ and $t$. For each arm $a$, let $\{Y_{a,i}\}_{i\geq 1}$
denote its latent i.i.d.\ reward stream, and define
$\bar Y_{a,n}:=n^{-1}\sum_{i=1}^{n}Y_{a,i}$.
By standard sub-Gaussian concentration and
a union bound over all arms and sample counts,
with probability at least $1-\delta$,
\[
|\overline Y_{a,n}-r(a)|
\le\sqrt{\frac{8L}{n}},
\qquad
\forall a\in\mathcal A,\ n\in[T].
\]
On this event $\mathcal E$, the clipped
optimistic estimates satisfy
\begin{equation}
0\le \widehat r_{t-1}(a)-r(a)
\le\min\left\{
1,\,
2\sqrt{\frac{8L}{N_{t-1}(a)\vee1}}
\right\}
\label{app:eq:confidence-width}
\end{equation}
for all $t$ and $a$.
The bound also holds at zero count,
where $\widehat r_{t-1}(a)=1$.

\paragraph{Fast regret bound.}
Let $e_t=(e_{t,a})_{a\in\mathcal A}
=\widehat r_{t-1}-r$ denote the optimistic
reward estimation error vector.
By the Gibbs formula,
\[
\log\frac{\widehat\pi_t(a)}
{\pi_{\nu,\eta}^\star(a)}
=
\eta e_{t,a}
-\log\frac{Z_\eta(\widehat r_{t-1})}
{Z_\eta(r)}.
\]
Consequently, expanding the KL divergence gives
\[
\begin{aligned}
\KL(\pi_t\mid\pi_{\nu,\eta}^\star)
&=\KL(\pi_t\mid\widehat\pi_t)
+\eta\sum_{a\in\mathcal A}\pi_t(a)e_{t,a}
-\log\frac{Z_\eta(\widehat r_{t-1})}
{Z_\eta(r)},\\
\KL(\widehat\pi_t\mid\pi_{\nu,\eta}^\star)
&=\eta\sum_{a\in\mathcal A}\widehat{\pi}_t(a)e_{t,a}
-\log\frac{Z_\eta(\widehat r_{t-1})}
{Z_\eta(r)}.
\end{aligned}
\]
Subtracting these identities cancels the
normalization terms and yields
\begin{equation}
\begin{aligned}
\frac1\eta\KL(\pi_t\mid\pi_{\nu,\eta}^\star)
&=\frac1\eta\KL(\pi_t\mid\widehat\pi_t)
+\frac1\eta\KL(\widehat\pi_t\mid
\pi_{\nu,\eta}^\star)+(\pi_t-\widehat\pi_t)^\top e_t.
\end{aligned}
\label{app:eq:regret-decomposition}
\end{equation}
On $\mathcal E$, optimism gives $e_{t,a}\ge0$.
Since
$\widehat\pi_t(a)=
\pi_{\nu,\eta}^\star(a)\text{exp}({\eta e_{t,a}})/
\sum_j\pi_{\nu,\eta}^\star(j)\text{exp}(\eta e_{t,j})$,
using $e^{-x}\le1-x+x^2/2$ and
$\log x\le x-1$ yields
\[
\begin{aligned}
\frac1\eta\KL(\widehat\pi_t\mid\pi_{\nu,\eta}^\star)
&=\sum_a\widehat\pi_t(a)e_{t,a}
+\frac1\eta\log\sum_a\widehat\pi_t(a)\text{exp}(-\eta e_{t,a})\\
&\le\frac\eta2\sum_a\widehat\pi_t(a)e_{t,a}^2
\le \eta\sum_a\pi_t(a)e_{t,a}^2.
\end{aligned}
\]
The inequalities
\[
\sum_a\frac{(\pi_t(a)-\widehat\pi_t(a))^2}
{\pi_t(a)+\widehat\pi_t(a)}
\le2\sum_a(\sqrt{\pi_t(a)}-\sqrt{\widehat\pi_t(a)})^2
\le2\KL(\pi_t\mid\widehat\pi_t),
\]
where the last step follows from Jensen's inequality,
combined with weighted Cauchy--Schwarz and
$\widehat\pi_t(a)\le2\pi_t(a)$ yield
\[
\begin{aligned}
|(\pi_t-\widehat\pi_t)^\top e_t|
&\le\sqrt{2\KL(\pi_t\mid\widehat\pi_t)
\sum_a(\pi_t(a)+\widehat\pi_t(a))e_{t,a}^2}\\
&\le\sqrt{\frac6\eta\KL(\pi_t\mid\widehat\pi_t)\eta\sum_a\pi_t(a)e_{t,a}^2}
\le\frac1\eta\KL(\pi_t\mid\widehat\pi_t)+\frac32\eta\sum_a\pi_t(a)e_{t,a}^2.
\end{aligned}
\]
Combining these bounds, on $\mathcal E$,
\begin{equation}
\frac1\eta\KL(\pi_t\mid\pi_{\nu,\eta}^\star)
\le\frac2\eta\KL(\pi_t\mid\widehat\pi_t)+3\eta\sum_a\pi_t(a)e_{t,a}^2.
\label{app:eq:fast-regret}
\end{equation}

\paragraph{Slow regret bound.}
Using the Gibbs log-ratio identity above
and expanding the KL divergence, we obtain
\[
\begin{aligned}
\frac1\eta\KL(\pi_t\mid\pi_{\nu,\eta}^\star)
&=\frac1\eta\KL(\pi_t\mid\widehat\pi_t)
+\sum_{a\in\mathcal A}\pi_t(a)e_{t,a}+\frac1\eta
\log\frac{Z_\eta(r)}
{Z_\eta(\widehat r_{t-1})}.
\end{aligned}
\]
On $\mathcal E$, optimism implies
$Z_\eta(\widehat r_{t-1})\ge Z_\eta(r)$,
so the logarithmic term is nonpositive.
On $\mathcal E^c$, clipping ensures
$|e_{t,a}|\le1$ and
$\left|
\frac1\eta
\log\frac{Z_\eta(r)}
{Z_\eta(\widehat r_{t-1})}
\right|\le1$.
Thus, the one-round regret is at most
$\eta^{-1}\KL(\pi_t\mid\widehat\pi_t)+2$
on $\mathcal E^c$.

\paragraph{Summing the confidence widths.}
For any nonnegative function $f$ of the
previous sample count, conditional expectation
$\E_\nu[\one\{a_t=a\}\mid\mathcal H_{t-1}]=\pi_t(a)$
implies
\[
\E_\nu\left[
\sum_{t=1}^T\sum_a\pi_t(a)
 f(N_{t-1}(a))\right]
=
\E_\nu\left[
\sum_{t=1}^T
 f(N_{t-1}(a_t))\right].
\]
Along each realized path, the previous
counts on successive visits to an arm are
$0,1,\ldots,N_T(a)-1$. The harmonic and
square-root sums therefore yield
\[
\begin{aligned}
\E_\nu\left[
\sum_{t=1}^T\sum_a
\frac{\pi_t(a)}{N_{t-1}(a)\vee1}
\right]
&\le K(2+\log T),\\
\E_\nu\left[
\sum_{t=1}^T\sum_a
\frac{\pi_t(a)}{\sqrt{N_{t-1}(a)\vee1}}
\right]
&\le2K+2\sqrt{KT}.
\end{aligned}
\]
On $\mathcal E$, Eq.~\eqref{app:eq:confidence-width}
gives $e_{t,a}^2\le32L/(N_{t-1}(a)\vee1)$
and $e_{t,a}\le4\sqrt{2L/(N_{t-1}(a)\vee1)}$.
Applying the two summation bounds without
conditioning on $\mathcal E$, and accounting
for its complement separately, gives
\[
\begin{aligned}
\overline{\Reg}_{T,\nu,\eta}(\Alg)
&\le2\eta^{-1}\E_\nu\left[\sum_{t=1}^T\KL(\pi_t\mid\widehat\pi_t)\right]
+96\eta LK(2+\log T)+2T\delta,\\
\overline{\Reg}_{T,\nu,\eta}(\Alg)
&\le\eta^{-1}\E_\nu\left[\sum_{t=1}^T\KL(\pi_t\mid\widehat\pi_t)\right]
+8\sqrt{2L}(K+\sqrt{KT})+2T\delta.
\end{aligned}
\]
Taking the smaller of these two
unconditional bounds and then the
supremum over instances proves
\eqref{app:eq:learning-bound}.

\paragraph{Uniform contrast geometry.}
The plug-in estimator satisfies
\begin{equation}
\begin{aligned}
\loss_\nu(\widehat\tau)
&=\max_{a\in\mathcal A}
(\widetilde r_T(a)-r(a))
-\min_{a\in\mathcal A}
(\widetilde r_T(a)-r(a))\\
&\le2\|\widetilde r_T-r\|_\infty.
\end{aligned}
\label{app:eq:contrast-error}
\end{equation}

\paragraph{Adaptive sampling and inference.}
Suppose that $\pi_t(a)\ge\ell$ for every
arm and round. A multiplicative Chernoff
argument for predictable sampling
probabilities gives
\begin{equation}
\Pr_\nu\left(N_T(a)<T\ell/2\right)
\le\exp(-T\ell/8).
\label{app:eq:count-tail}
\end{equation}
Indeed, for $I_t=\one\{a_t=a\}$ and
$\lambda>0$, predictability gives
\[
\E_\nu[\text{exp}(-\lambda I_t)\mid\mathcal H_{t-1}]
\le\exp\{-\ell(1-\text{exp}(-\lambda))\}.
\]
Iterating and applying Markov's inequality
at $\lambda=\log2$ yields
\eqref{app:eq:count-tail}.

Applying the maximal
inequality to the exponential
supermartingale
\[\exp\left(
\varepsilon\sum_{i=1}^n(Y_{a,i}-r(a))
-\frac{n\varepsilon^2}{2}
\right)\]
and its negative counterpart gives, for
every $n_0\ge1$ and $\varepsilon>0$,
\begin{equation}
\Pr_\nu\left(
\sup_{n\ge n_0}
|\overline Y_{a,n}-r(a)|>\varepsilon
\right)
\le2\exp(-n_0\varepsilon^2/2).
\label{app:eq:prefix-tail}
\end{equation}
Indeed, a deviation at some $n\ge n_0$
forces one of these supermartingales above
$\exp(n_0\varepsilon^2/2)$, so the maximal
inequality yields the stated probability.
This bound is uniform over prefixes and
hence remains valid for adaptive final counts.

Combining \eqref{app:eq:count-tail} and
\eqref{app:eq:prefix-tail}, followed by
a union bound over arms, yields
\[
\begin{aligned}
&\Pr_\nu\left(
\|\widetilde r_T-r\|_\infty>\varepsilon
\right)\le
K\exp(-T\ell/8)
+2K\exp(-T\ell\varepsilon^2/4),
\end{aligned}
\]
for $0<\varepsilon\le1$.

If $T\ell\ge16\log(2K)$, choose
$\varepsilon_0=
\sqrt{8\log(2K)/(T\ell)}\le1$.
Tail integration gives
\[
\begin{aligned}
\E_\nu[\|\widetilde r_T-r\|_\infty]
&\le\varepsilon_0+K\exp(-T\ell/8)\\
&\quad+
\frac{4K}{T\ell\varepsilon_0}
\exp(-T\ell\varepsilon_0^2/4)\\
&\le C\sqrt{\frac{\log(2K)}{T\ell}}
\end{aligned}
\]
for a universal constant $C>0$.
For $T\ell<16\log(2K)$, including
$\ell=0$, the trivial bound
$\|\widetilde r_T-r\|_\infty\le1$
gives the same order, since
$\min\{1,\sqrt{\log(2K)/(1+T\ell)}\}$
is bounded below by a positive constant.

Therefore, by
\eqref{app:eq:contrast-error},
\[
\sup_{\nu\in\G_K}
\E_\nu[\loss_\nu(\widehat\tau)]
=O\left(
\min\left\{
1,\sqrt{\frac{\log(2K)}{1+T\ell}}
\right\}
\right),
\]
which proves \eqref{app:eq:adaptive-inference}.

\end{proof}

\subsection{Computational Complexity of Algorithm \ref{alg:dynamic}}
\label{app:calibration-complexity}

We now justify the per-round real-arithmetic
complexity of Algorithm~\ref{alg:bisection}; this calculation is
separate from the statistical guarantees.
Let $q(j_1)\le\cdots\le q(j_K)$ be the
sorted coordinates of its input, and let
$\ell\in(0,1/(2K)]$.
If the first $m$ coordinates are fixed at
the floor, set
\[
\gamma_m =
\frac{1-m\ell}{\sum_{i=m+1}^{K}q(j_i)},
\qquad 0\le m\le K-1.
\]
Choose an active prefix satisfying
$\gamma_m q(j_m)\le\ell\le\gamma_m q(j_{m+1})$,
omitting the first inequality at $m=0$.
Then $P_\ell(q)(j)=\max\{\ell,\gamma_m q(j)\}$.
Writing
$A_m=\sum_{i=1}^m\log q(j_i)$,
the projection cost is
\begin{equation}
\KL(P_\ell(q)\mid q)
=m\ell\log\ell-\ell A_m
+(1-m\ell)\log\gamma_m.
\label{app:eq:projection-cost}
\end{equation}
For $\ell\le\min_a q(a)$, this cost is zero.
After one $O(K\log K)$ sort and prefix/suffix
precomputation, each cost evaluation takes
$O(K)$ arithmetic operations.

The initial bisection floor is
$\ell_{\mathrm{init}}=
\min\{\min_a q(a),1/(2K)\}>0$.
The bisection terminates after at most
$O(1+\log((1/(2K))/\ell_{\mathrm{init}}))$
midpoint evaluations. For
$q=\widehat\pi_t$, clipped optimistic
scores imply
$\min_a q(a)\ge\pi_{\min}\exp(-\eta)$.
Thus the per-round real-arithmetic cost is
\begin{equation}
O\left(
K\log K+K\left(
1+\eta+\log\frac1{K\pi_{\min}}
\right)\right).
\label{app:eq:calibration-complexity}
\end{equation}
Consequently, the total real-arithmetic
complexity of Algorithm~\ref{alg:dynamic}
over $T$ rounds is
\[
O\left(
TK\log K+
TK\left[
1+\eta+\log\frac{1}{K\pi_{\min}}
\right]
\right).
\]
The bound counts arithmetic operations, including
exponentials and logarithms, and assumes exact
KL comparisons and sampling; it is not a uniform
finite-precision bit-complexity guarantee.

\subsection{An Offline Capacity-Based Alternative}
\label{app:offline-capacity}

\subsubsection{Algorithm \texttt{Offline KL-Calibrated UCB}}

Unlike Algorithm~\ref{alg:dynamic}, which
calibrates the sampling floor at every round,
the offline variant precomputes a feasible
approximation $\widetilde z_R$ of
$N_{\star,\eta}(R)/T$ using
Algorithm~\ref{alg:exact-capacity}.
Specifically, we require
\begin{equation}
\frac{N_{\star,\eta}(R)}{2T}
\le\widetilde z_R
\le\frac{N_{\star,\eta}(R)}{T},
\qquad
H_\eta(\widetilde z_R)
\le\frac{\eta R}{T}.
\label{eq:offline-capacity-approx}
\end{equation}
Use Algorithm~\ref{alg:exact-capacity} with the following explicit
modifications: omit the absolute-tolerance input $\varepsilon$,
retain initialization $[\ell_{\mathrm{lo}},\ell_{\mathrm{hi}}]=[0,1/K]$,
replace its while condition by
$\ell_{\mathrm{hi}}>2\ell_{\mathrm{lo}}$, and return the unscaled
floor $\widetilde z_R=\ell_{\mathrm{lo}}$ (not $T\ell_{\mathrm{lo}}$).
All feasibility tests are unchanged. The lower endpoint is feasible
and the interval contains $N_{\star,\eta}(R)/T$, so termination gives
\eqref{eq:offline-capacity-approx}. Appendix~\ref{app:offline-complexity}
proves finite termination, including $R=0$.

The algorithm then fixes the sampling floor
$\ell_{\mathrm{off}}=\widetilde z_R/4$
throughout the experiment.
At each round, it constructs the same
optimistic Gibbs policy $\widehat\pi_t$
and selects
$\pi_t=P_{\ell_{\mathrm{off}}}(\widehat\pi_t)$.
The final policy-contrast estimator also
remains unchanged.
The complete procedure is summarized in
Algorithm~\ref{alg:offline-capacity}.

\begin{algorithm}[H]
\caption{\texttt{Offline KL-Calibrated UCB}}
\label{alg:offline-capacity}
\begin{algorithmic}[1]
\State \textbf{Input:} $T,K\ge2$, $\eta>0$,
       full-support $\pref$, and $R\ge0$.

\State Compute $\widetilde z_R$ satisfying
\eqref{eq:offline-capacity-approx}
using Algorithm~\ref{alg:exact-capacity}
with relative stopping $\ell_{\mathrm{hi}}>2\ell_{\mathrm{lo}}$.

\State Set $\ell_{\mathrm{off}}
       =\widetilde z_R/4$.
\State Initialize $N_0(a)=\bar r_0(a)=0$
       for all $a\in\mathcal A$.
\For{$t=1,\ldots,T$}
  \State Compute $\widehat r_{t-1}$ and
         $\widehat\pi_t$ by
         \eqref{eq:optimistic-scores}--
         \eqref{eq:optimistic-gibbs}.
  \State Set
         $\pi_t=P_{\ell_{\mathrm{off}}}
         (\widehat\pi_t)$.
  \State Draw $a_t\sim\pi_t$, observe
         the reward, and update
         $N_t$ and $\bar r_t$.
\EndFor
\State \textbf{Return:} The contrast
       estimator $\widehat\tau$ from
       Algorithm~\ref{alg:dynamic}.
\end{algorithmic}
\end{algorithm}

\subsubsection{Regret and Inference Guarantees of \texttt{Offline KL-Calibrated UCB}}

We next show that \texttt{Offline KL-Calibrated UCB}
achieves the same regret and inference
guarantees as Algorithm~\ref{alg:dynamic}.

\begin{theorem}[Offline KL-Calibrated UCB]
\label{thm:offline-capacity}
Under the assumptions of
Theorem~\ref{thm:upper}, suppose that
$\widetilde z_R$ satisfies
\eqref{eq:offline-capacity-approx}.
Then Algorithm~\ref{alg:offline-capacity}
satisfies, for every $a\in\mathcal A$
and $t\in[T]$,
\begin{equation}
\pi_t(a)\ge
\frac{N_{\star,\eta}(R)}{8T},
\qquad
\frac1\eta\sum_{t=1}^T
\KL(\pi_t\mid\widehat\pi_t)
\le\frac R4
\label{eq:offline-certificates}
\end{equation}
almost surely. Consequently,
\begin{align}
\sup_{\nu\in\G_K}
\overline{\Reg}_{T,\nu,\eta}(\Alg)
&\le B_{T,K}(\eta)+\frac R2,
\label{eq:offline-regret}\\
\sup_{\nu\in\G_K}
\E_\nu[\loss_\nu(\widehat\tau)]
&=O\left(
\min\left\{
1,
\sqrt{\frac{\log(K)}
{1+N_{\star,\eta}(R)}}
\right\}
\right).
\label{eq:offline-inference}
\end{align}
If the exact capacity is computed,
the sampling guarantee improves to
$\pi_t(a)\ge N_{\star,\eta}(R)/(4T)$.
\end{theorem}

\begin{proof}
We first establish the sampling coverage
and KL budget guarantees, and then apply
Lemma~\ref{lem:learning-inference} to bound
regret and inference error.

\paragraph{Sampling coverage and KL budget.}
Fix any round $t$ and sample history.
Since the optimistic reward estimates lie
in $[0,1]^\mathcal A$, the policy
$\widehat\pi_t$ belongs to the Gibbs
policy family defining $H_\eta$.
By \eqref{eq:offline-capacity-approx},
\[
\KL\left(
P_{\widetilde z_R}(\widehat\pi_t)
\mid\widehat\pi_t
\right)
\le H_\eta(\widetilde z_R)
\le\frac{\eta R}{T}.
\]

The mixture $\frac34\widehat\pi_t+
\frac14P_{\widetilde z_R}(\widehat\pi_t)$
assigns at least $\widetilde z_R/4$
probability to every arm.
By the optimality of the KL projection
and convexity of KL divergence,
\[
\begin{aligned}
\KL\left(
P_{\widetilde z_R/4}(\widehat\pi_t)
\mid\widehat\pi_t
\right)&\le
\KL\left(
\frac34\widehat\pi_t+
\frac14P_{\widetilde z_R}(\widehat\pi_t)
\mid\widehat\pi_t
\right)\\
&\le\frac14
\KL\left(
P_{\widetilde z_R}(\widehat\pi_t)
\mid\widehat\pi_t
\right)
\\&\le\frac{\eta R}{4T}.
\end{aligned}
\]

Since Algorithm~\ref{alg:offline-capacity}
uses the fixed floor
$\ell_{\mathrm{off}}=\widetilde z_R/4$,
we obtain, for every $a$ and $t$,
\[
\pi_t(a)\ge\frac{\widetilde z_R}{4}
\ge\frac{N_{\star,\eta}(R)}{8T},
\]
and
\[
\frac1\eta\sum_{t=1}^T
\KL(\pi_t\mid\widehat\pi_t)
\le\frac R4.
\]
This proves
\eqref{eq:offline-certificates}.
If the exact capacity is computed,
the sampling lower bound improves to
$N_{\star,\eta}(R)/(4T)$.

\paragraph{Regret and inference bounds.}
The fixed floor is deterministic and
satisfies
$\ell_{\mathrm{off}}\le1/(2K)$.
Therefore, Lemma~\ref{lem:learning-inference}
applies to the offline algorithm.
Using the KL budget guarantee above,
\[
\begin{aligned}
\sup_{\nu\in\G_K}
\overline{\Reg}_{T,\nu,\eta}
(\Alg)&\le B_{T,K}(\eta)
+\frac2\eta
\sup_{\nu\in\G_K}
\E_\nu\left[
\sum_{t=1}^T
\KL(\pi_t\mid\widehat\pi_t)
\right]\\
&\le B_{T,K}(\eta)+\frac R2,
\end{aligned}
\]
proving \eqref{eq:offline-regret}.

Similarly, the uniform sampling guarantee
and Lemma~\ref{lem:learning-inference} yield
\[
\begin{aligned}
&\sup_{\nu\in\G_K}
\E_\nu[\loss_\nu(\widehat\tau)]=O\left(
\min\left\{
1,\sqrt{
\frac{\log(2K)}
{1+N_{\star,\eta}(R)}
}
\right\}
\right).
\end{aligned}
\]
This proves \eqref{eq:offline-inference}
and completes the proof.
\end{proof}

\subsubsection{Computational complexity of \texttt{Offline KL-Calibrated UCB}}\label{app:offline-complexity}

We first bound the number of bisection
iterations.
Since every Gibbs policy satisfies
$\pi_{\nu,\eta}^\star(a)\ge
\pi_{\min}e^{-\eta}$, we have
\[
\frac{N_{\star,\eta}(R)}{T}
\ge\pi_{\min}e^{-\eta}>0.
\]
The bisection starts from $[0,1/K]$
and maintains
\[
\ell_{\mathrm{lo}}
\le\frac{N_{\star,\eta}(R)}{T}
\le\ell_{\mathrm{hi}}.
\]
After $m$ iterations, the interval
width is $1/(K2^m)$.
Once
\[
\ell_{\mathrm{hi}}-\ell_{\mathrm{lo}}
\le\frac{\pi_{\min}e^{-\eta}}{2},
\]
we have
\[
\ell_{\mathrm{lo}}
\ge\frac{N_{\star,\eta}(R)}{T}
-(\ell_{\mathrm{hi}}-\ell_{\mathrm{lo}})
\ge\frac{\pi_{\min}e^{-\eta}}{2}.
\]
Hence
$\ell_{\mathrm{hi}}\le2\ell_{\mathrm{lo}}$,
and the algorithm terminates.
This requires at most
\[
O\left(
1+\eta+\log\frac{1}{K\pi_{\min}}
\right)
\]
bisection iterations, even when
$\ell_{\mathrm{lo}}$ is initialized at zero.

As established in
Section~\ref{app:capacity-computation},
precomputing the sorted Gibbs policies
for all $2^K$ binary reward vectors costs
$O(2^K K\log K)$ operations.
Each subsequent bisection iteration
evaluates $H_\eta$ in $O(2^K K)$
operations using the precomputed
quantities.
Combining these costs, the total offline
real-arithmetic complexity is
\begin{equation}
O\left(
2^K K\left[
\log K+1+\eta+
\log\frac{1}{K\pi_{\min}}
\right]
\right).
\label{eq:offline-precomputation-cost}
\end{equation}

After precomputation, each online round
only requires constructing the optimistic
Gibbs policy in $O(K)$ operations and
evaluating a fixed-floor KL projection
in $O(K\log K)$ operations.
Therefore, the total computational
complexity over the entire horizon is
\[
O\left(
2^K K\left[
\log K+1+\eta+
\log\frac{1}{K\pi_{\min}}
\right]
+TK\log K
\right).
\]
All complexity bounds assume exact
real arithmetic and KL comparisons.

\section{Additional Experiments}
\label{app:budget}

We examine the effect of the design budget $R$ on the regret–inference trade-off. We use the same experimental setting as in Section~\ref{sec:experiments}, fixing $\eta=5$ and varying $R=c\min\{\eta K,\sqrt{KT}\}$, where $c\in\{10,20,50,100\}$. We compare KL-Calibrated UCB and Offline KL-Calibrated UCB over 50 independent runs.

\begin{figure}[t]
    \centering
    \includegraphics[width=\linewidth]{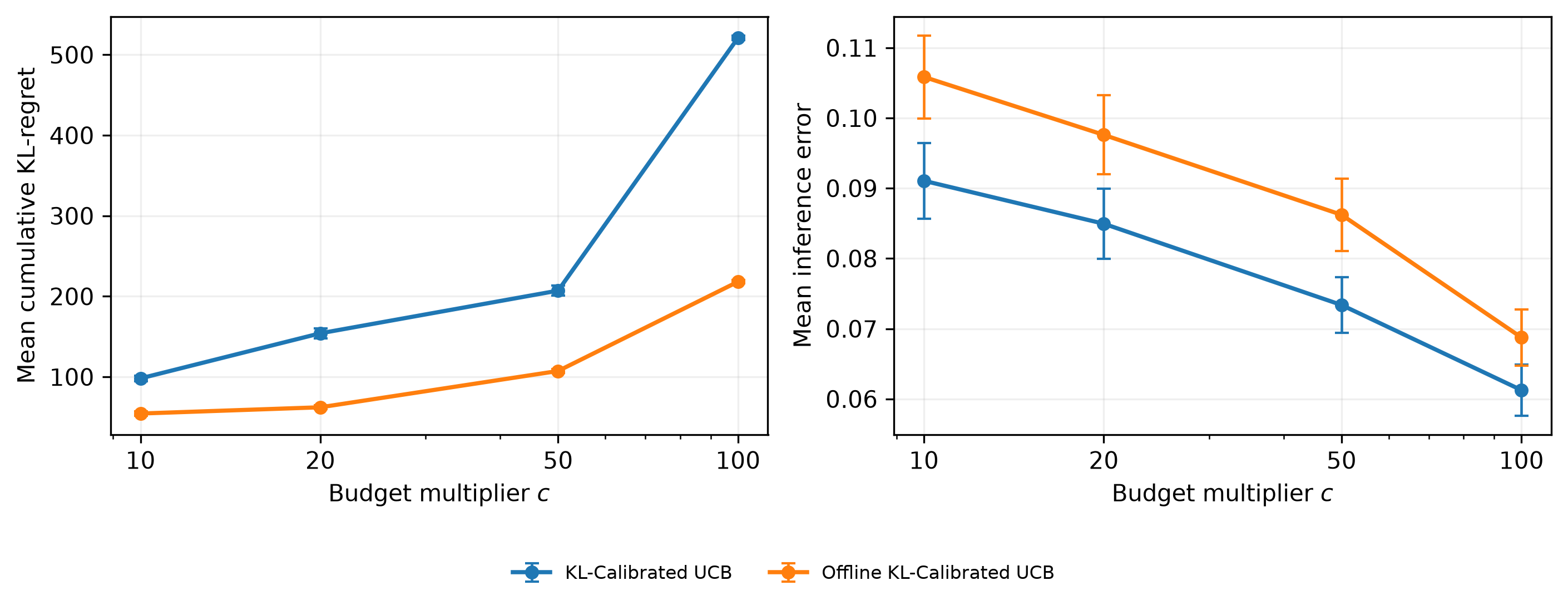}
    \caption{
       Sensitivity to the design budget $R$ for
$\eta=5$. Error bars represent one standard error
across 50 independent runs.
    }
    \label{fig:budget_sensitivity}
\end{figure}

Figure~\ref{fig:budget_sensitivity} shows that increasing the design budget reduces inference error for both algorithms at the cost of higher cumulative regret, illustrating the regret–inference trade-off in practice.

\end{document}